\documentclass[letterpaper, 10 pt, conference]{ieeeconf}
\IEEEoverridecommandlockouts
\usepackage{amsmath,amssymb,amsfonts}
\usepackage{cite}
\usepackage{algorithmic}
\usepackage{makecell}
\usepackage{graphicx}
\usepackage{textcomp}
\usepackage{xcolor}
\usepackage{tabularx,booktabs}
\usepackage{colortbl}
\usepackage[hidelinks]{hyperref}
\usepackage{orcidlink}
\usepackage{subcaption}
\usepackage{pifont}
\usepackage{adjustbox}
\usepackage[skins]{tcolorbox}
\definecolor{taskgreen}{RGB}{226,238,232}
\definecolor{taskpurple}{RGB}{232,228,241}
\definecolor{taskpink}{RGB}{245,226,238}
\newtcolorbox{taskbox}[1]{enhanced, colback=#1, colframe=#1!80!black, boxrule=0.3pt,
    arc=1.0mm, left=1.5mm, right=1.5mm, top=2.5mm, bottom=2.5mm, boxsep=0pt}
\usepackage{booktabs}
\usepackage{tikz}
\usepackage{float}
\usepackage{pgfplots}
\pgfplotsset{compat=1.18}
\usepackage{tabularx}
\usepackage{array}

\usetikzlibrary{shapes.geometric, calc, decorations.pathmorphing, positioning, decorations.markings, arrows.meta, backgrounds, fit}

\definecolor{figureblue}{HTML}{4C72B0}
\definecolor{figureorange}{HTML}{DD8452}
\definecolor{figuregreen}{HTML}{55A868}
\definecolor{figureviolet}{HTML}{9370DB}
\definecolor{figurecyan}{HTML}{4DBEEE}
\definecolor{figurered}{HTML}{C44E52}
\definecolor{figuregray}{HTML}{6f6f6f}
\definecolor{figureblack}{HTML}{121619}

\newcommand{\insetPhoto}[5]{%
    \begin{tikzpicture}[inner sep=0pt, outer sep=0pt]
        \node[anchor=north west] (base) at (0,0)
            {\includegraphics[width=0.32\linewidth]{#1}};
        \node[anchor=north west, xshift=#4, yshift=-#5, draw=white, line width=2pt] at (base.north west)
            {\includegraphics[width=#3\dimexpr0.32\linewidth\relax]{#2}};
    \end{tikzpicture}%
}
\newcommand{\collageTile}[9][]{%
    \node[anchor=north west, inner sep=0pt, outer sep=0pt, #1] (collagetile) at (#3,#4)
        {\adjincludegraphics[width=#5, trim={#6\width{} #7\height{} #8\width{} #9\height{}}, clip]{#2}};
    \draw[black!20, line width=0.25pt]
        ([shift={(-0.125pt,0.125pt)}]collagetile.north west) rectangle
        ([shift={(0.125pt,-0.125pt)}]collagetile.south east);
}
\newcommand{\cmark}{\ding{51}}
\newcommand{\xmark}{\ding{55}}

\makeatletter
\def\bstctlcite{\@ifnextchar[\@bstctlcite{\@bstctlcite[\@empty]}}
\def\@bstctlcite[#1]#2{\@bsphack
  \@for\@citeb:=#2\do{%
    \edef\@citeb{\expandafter\@firstofone\@citeb}%
    \if@filesw
      \immediate\write\@auxout{\string\citation{\@citeb}}%
    \fi}%
  \@esphack}
\makeatother

\graphicspath{ {./figures/} }

\def\BibTeX{{\rm B\kern-.05em{\sc i\kern-.025em b}\kern-.08em
    T\kern-.1667em\lower.7ex\hbox{E}\kern-.125emX}}

\title{\LARGE \bf
WARM-T: A Whole Arm Teleoperation Framework for Dexterous Manipulation and Robot Learning
}

\author{
    \authorblockN{
        Liyou Zhou\textsuperscript{\orcidlink{0009-0005-9491-9003}},
        Omar Faris\textsuperscript{\orcidlink{0000-0002-8023-969X}},
        Sebastian Pattinson\textsuperscript{\orcidlink{0000-0002-7851-7718}},
        Fulvio Forni\textsuperscript{\orcidlink{0000-0002-5728-0176}}
    }
    \authorblockA{Department of Engineering, University of Cambridge}
    \thanks{*This work was supported by the Engineering and Physical Sciences Research Council and AgriFoRwArdS CDT [EP/S023917/1]}
}

\begin{document}

\bstctlcite{IEEEexample:BSTcontrol}

\makeatother

\maketitle

\begin{abstract}
Teleoperation of robot arms is the backbone of dataset collection for imitation learning methods. Existing human-to-robot teleoperation solutions typically rely on mapping the human hand pose to the robot end-effector, rendering them ineffective for whole-arm teleoperation of redundant robot arms where null-space control is necessary for task execution. In this work, we propose WARM-T, a Whole-ARM Teleoperation framework that enables the intuitive control of the full robot arm articulation. Our method bridges the morphological difference between the human and robot arm by leveraging virtual model control, enabling the operation of different robot arms using a single algorithm. We demonstrate tasks where null-space control is crucial for success and highlight how the compliance and low-latency properties inherent to our approach enhance task performance. Finally, we show that the collected data can be used to train robotic policies for autonomous manipulation. All software is open-sourced and can be found at \url{https://cam-cambridge.github.io/warm-t-website}.
\end{abstract}

\section{Introduction}

State-of-the-art robot manipulation models rely on imitation learning from large-scale datasets to achieve strong generalisation and performance \cite{Ghosh-RSS-24, kimOpenVLAOpenSourceVisionLanguageAction2025}. The collection of such datasets typically involves human teleoperation, where an operator repeatedly performs tasks by controlling a robotic manipulator through dedicated input devices \cite{oneillOpenXEmbodimentRobotic2024, khazatskyDROIDLargeScaleInTheWild2024}. Existing teleoperation methods usually focus on controlling the end-effector ignoring the remainder of the robot body. With the rise of redundant robotic arms \cite{haddadinFrankaEmikaRobot2024}, enabling the ability to teleoperate the whole arm can unlock a new class of manipulation tasks previously infeasible with just end-effector control \cite{madanTACTICTactileVision2026a, morganAthenaZeroLowinertiaBimanual2026}.

\begin{figure}[t]
    \centering
    % Tile height = width * 9/16 here (16:9 crops); tune x, y, width and the four trim fractions per tile.
    \begin{tikzpicture}
        \definecolor{collagelavender}{HTML}{F0F0FF}
        \definecolor{collagemint}{HTML}{D6EEE5}
        \definecolor{collagepeach}{HTML}{FAE2D2}
        \definecolor{collageyellow}{HTML}{F8EDC7}
        % \collageTile{figures/title_image/processed_box_holding.jpeg}
        %     {0\columnwidth}{-0.185\columnwidth}{0.66\columnwidth}{0}{0}{0}{0}
        % \collageTile{figures/title_image/processed_deep_in_shelf.png}
        %     {0.67\columnwidth}{-0.185\columnwidth}{0.33\columnwidth}{0}{0.05}{0}{0.05}
        % \collageTile{figures/title_image/processed_open_arm_basket.png}
        %     {0.67\columnwidth}{-0.365\columnwidth}{0.33\columnwidth}{0}{0}{0}{0}
        \collageTile[fill=collagelavender]{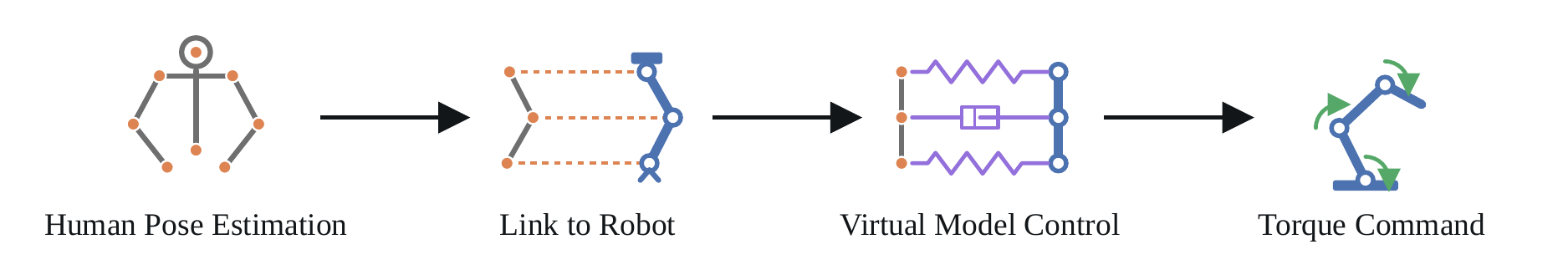}{0\columnwidth}{0\columnwidth}{\columnwidth}{0}{0}{0}{0}
        \fill[collageyellow] (0\columnwidth,-0.1825\columnwidth) rectangle
            (\columnwidth,-0.387\columnwidth);
        \fill[collagepeach] (0\columnwidth,-0.392\columnwidth) rectangle
            (\columnwidth,-0.5658\columnwidth);
        \fill[collagemint] (0\columnwidth,-0.5708\columnwidth) rectangle
            (\columnwidth,-0.747\columnwidth);
        \collageTile[minimum width=0.2425\columnwidth]{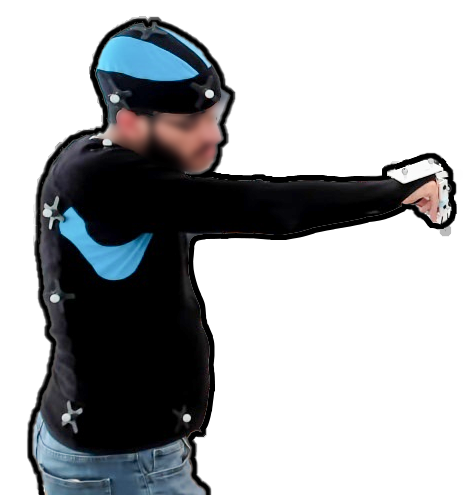}
            {0\columnwidth}{-0.185\columnwidth}{0.1912\columnwidth}{0}{0}{0}{0}
        \collageTile{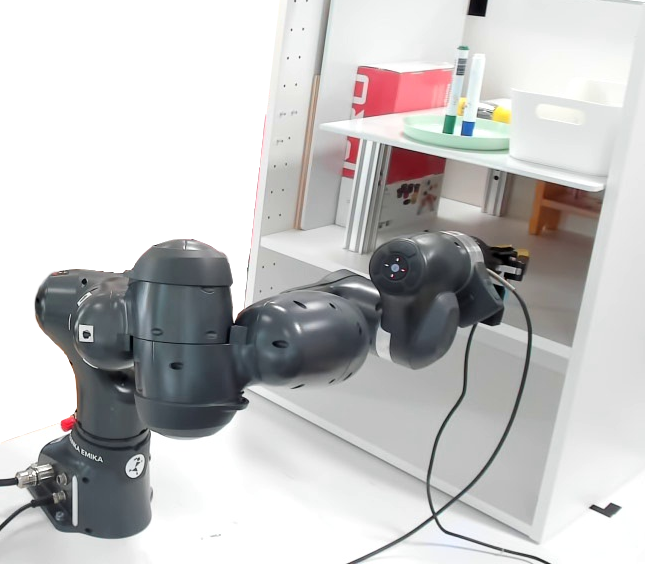}
            {0.2525\columnwidth}{-0.185\columnwidth}{0.2425\columnwidth}{0.05}{0}{0.1}{0.2}
        \collageTile{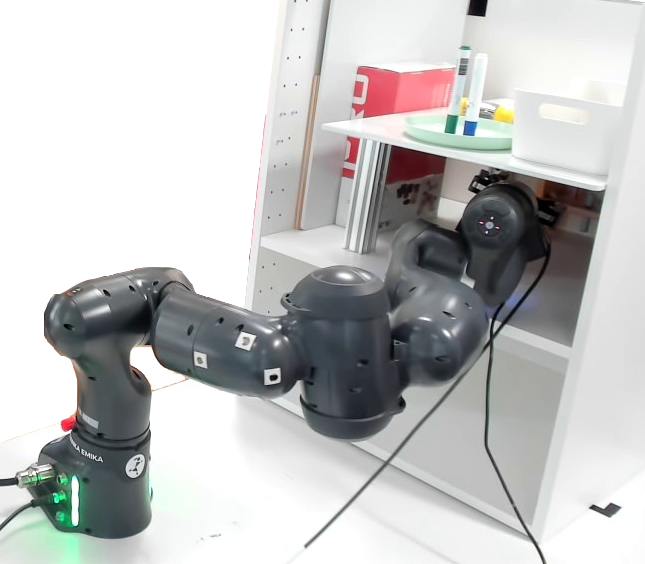}
            {0.505\columnwidth}{-0.185\columnwidth}{0.2425\columnwidth}{0.05}{0}{0.1}{0.2}
        \collageTile{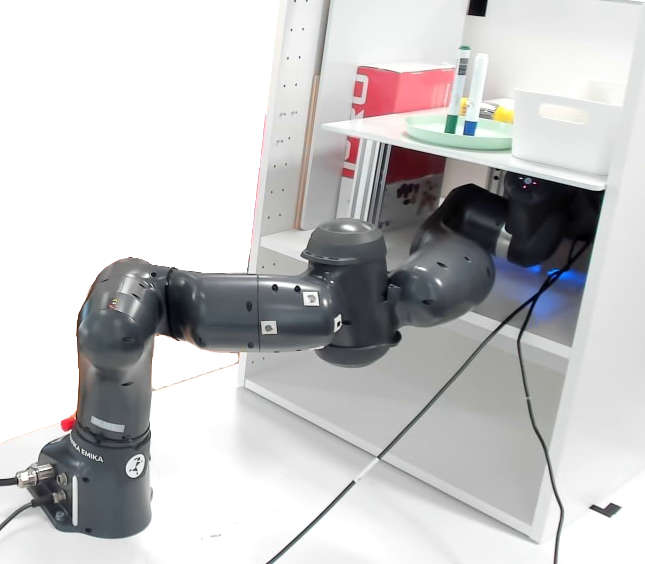}
            {0.7575\columnwidth}{-0.185\columnwidth}{0.2425\columnwidth}{0.05}{0}{0.1}{0.2}
        \collageTile{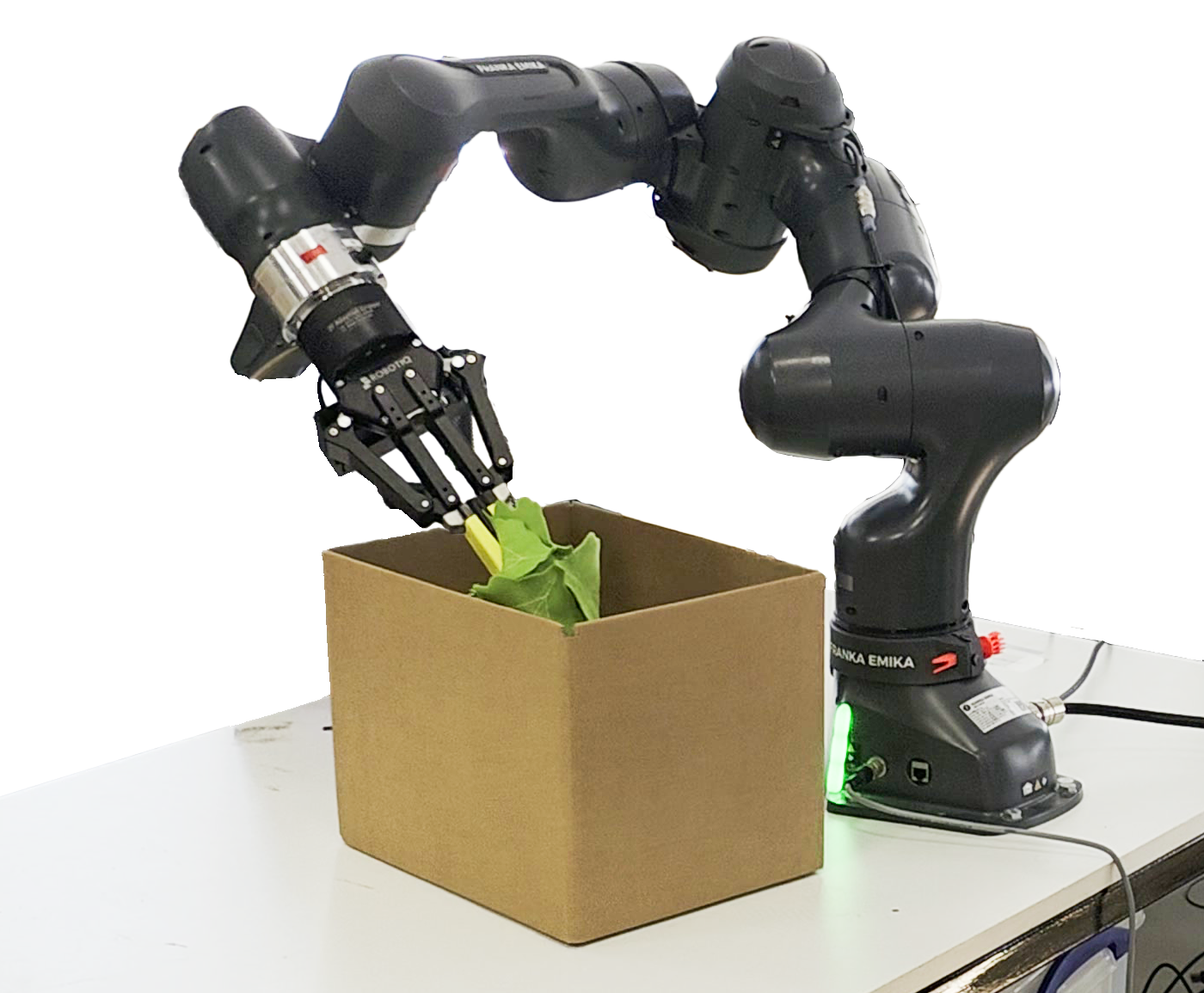}
            {0\columnwidth}{-0.3945\columnwidth}{0.2045\columnwidth}{0}{0}{0}{0}
        \collageTile{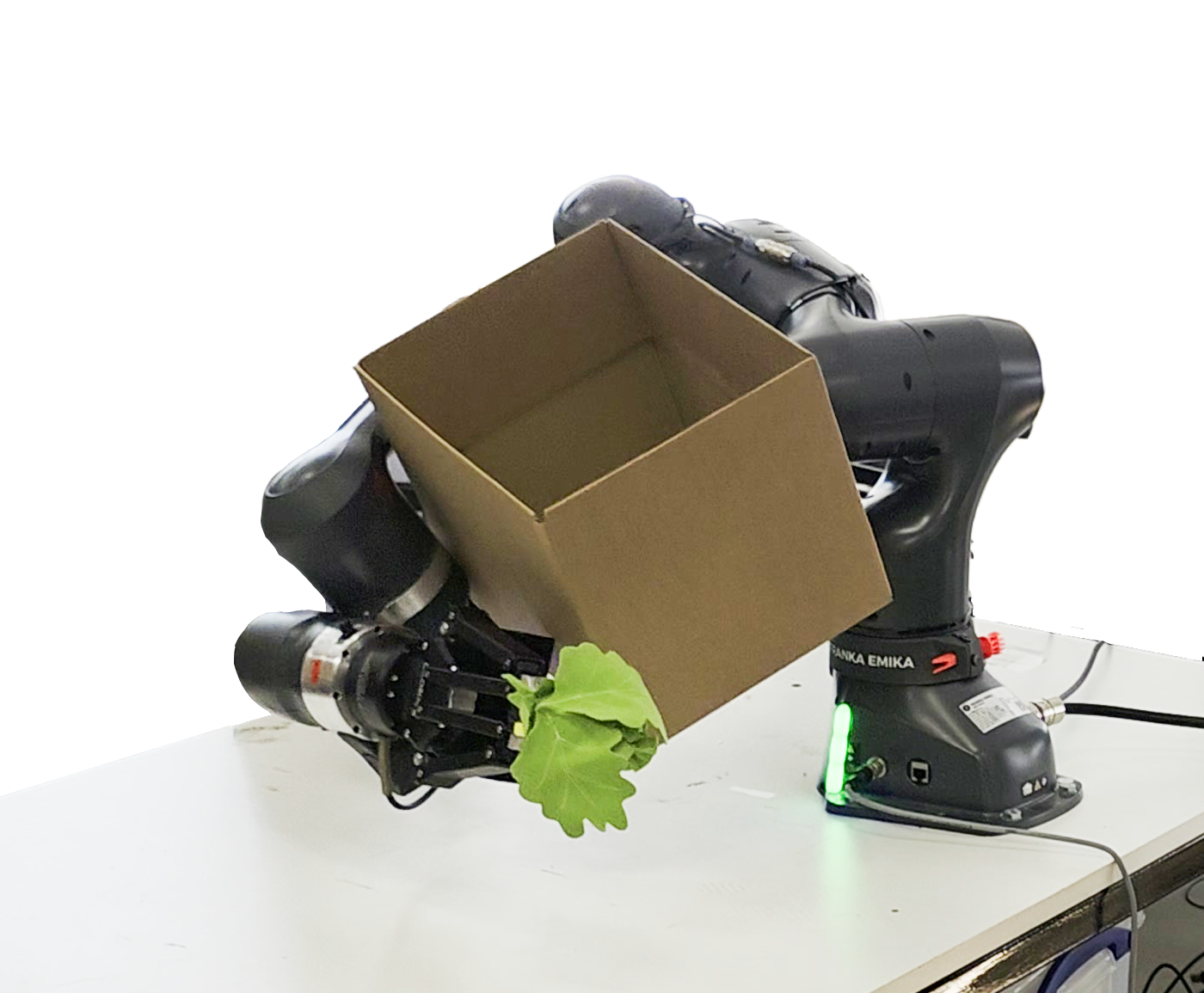}
            {0.2145\columnwidth}{-0.3945\columnwidth}{0.2045\columnwidth}{0}{0}{0}{0}
        \collageTile{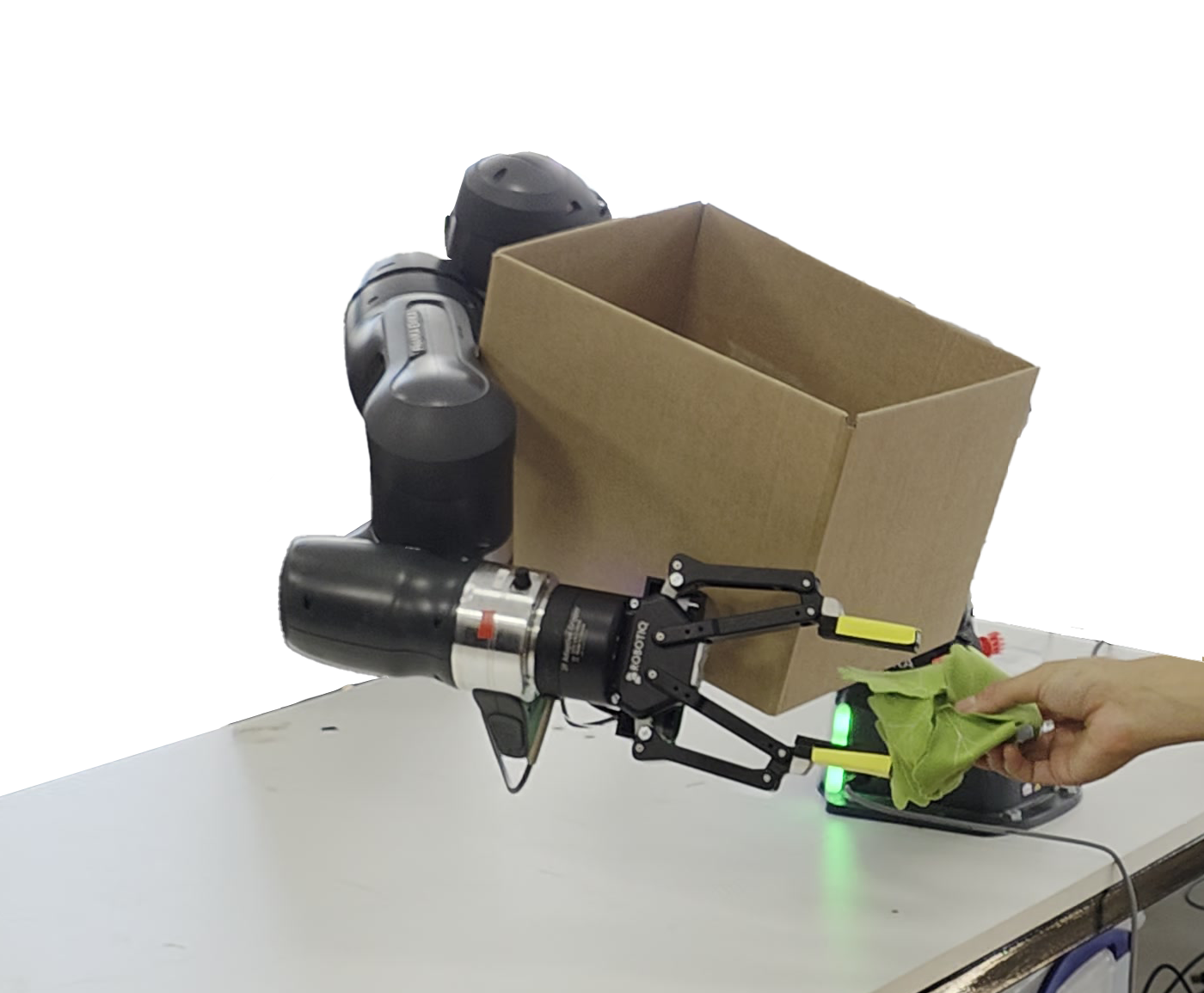}
            {0.429\columnwidth}{-0.3945\columnwidth}{0.2045\columnwidth}{0}{0}{0}{0}
        \collageTile{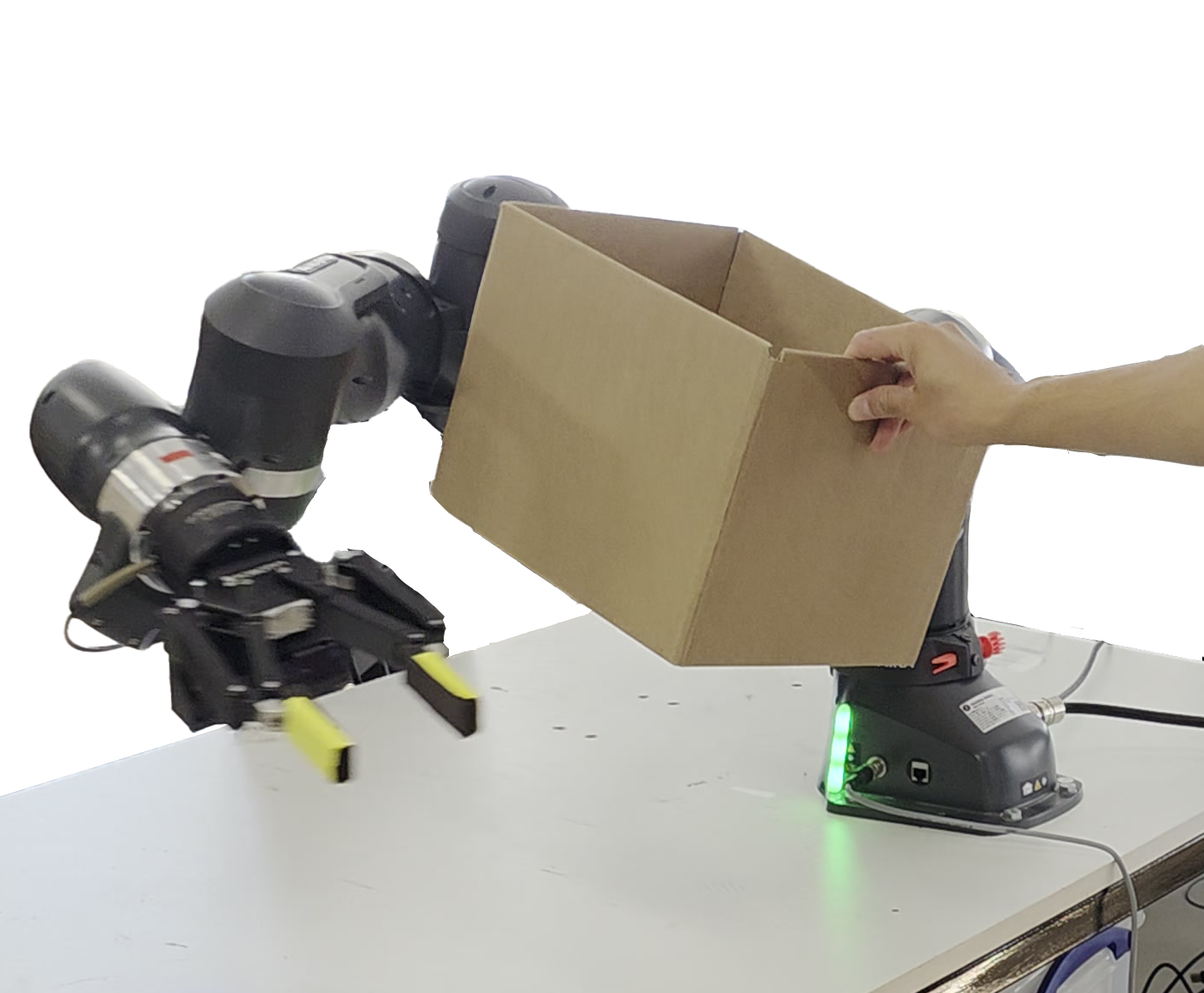}
            {0.6435\columnwidth}{-0.3945\columnwidth}{0.2045\columnwidth}{0}{0}{0}{0}
        \collageTile[minimum width=0.142\columnwidth]{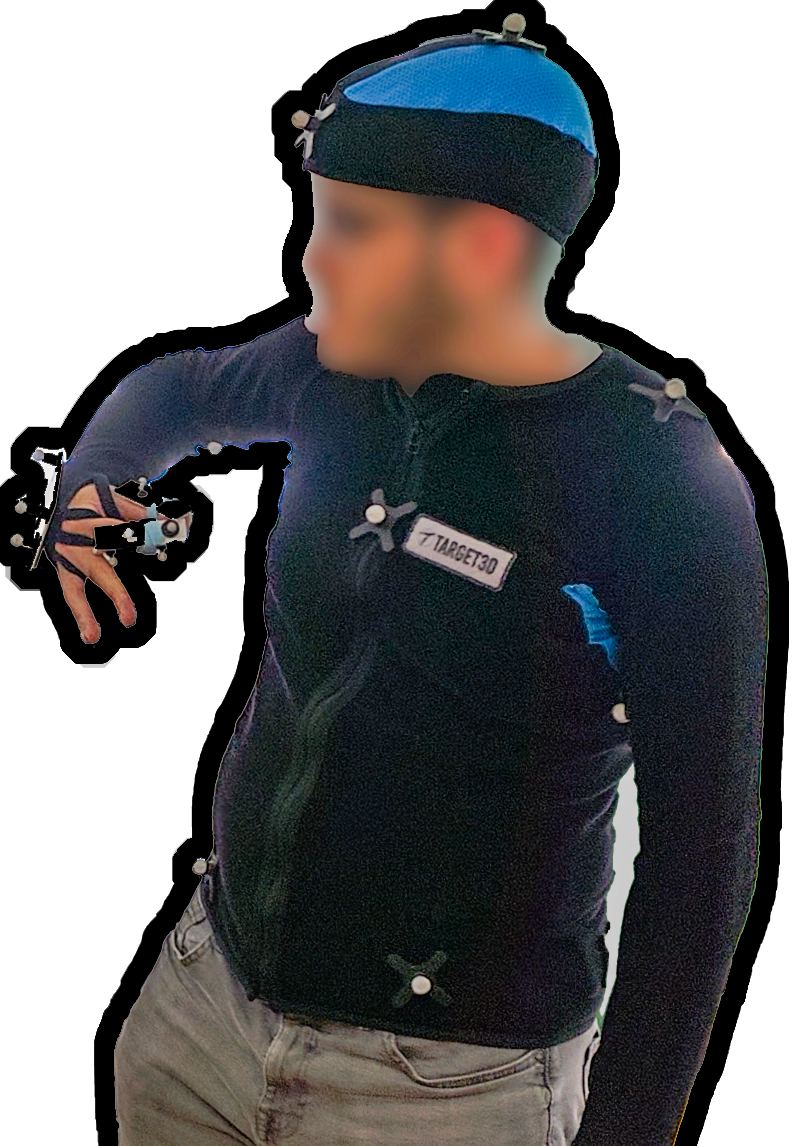}
            {0.858\columnwidth}{-0.3945\columnwidth}{0.1181\columnwidth}{0}{0}{0}{0}
        \collageTile[minimum width=0.2425\columnwidth]{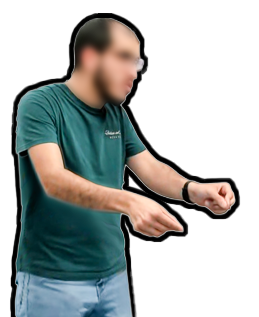}
            {0\columnwidth}{-0.5733\columnwidth}{0.1398\columnwidth}{0}{0}{0}{0}
        \collageTile{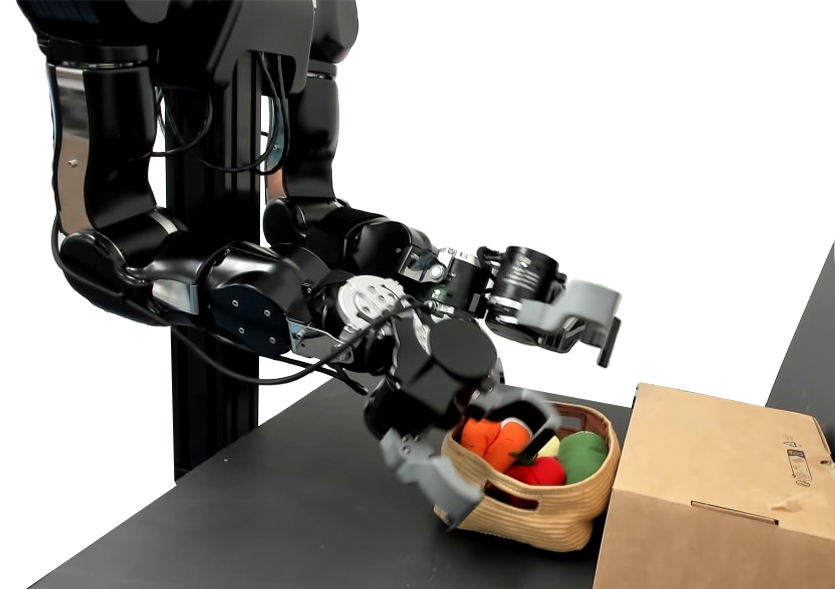}
            {0.2525\columnwidth}{-0.5733\columnwidth}{0.2425\columnwidth}{0}{0}{0}{0}
        \collageTile{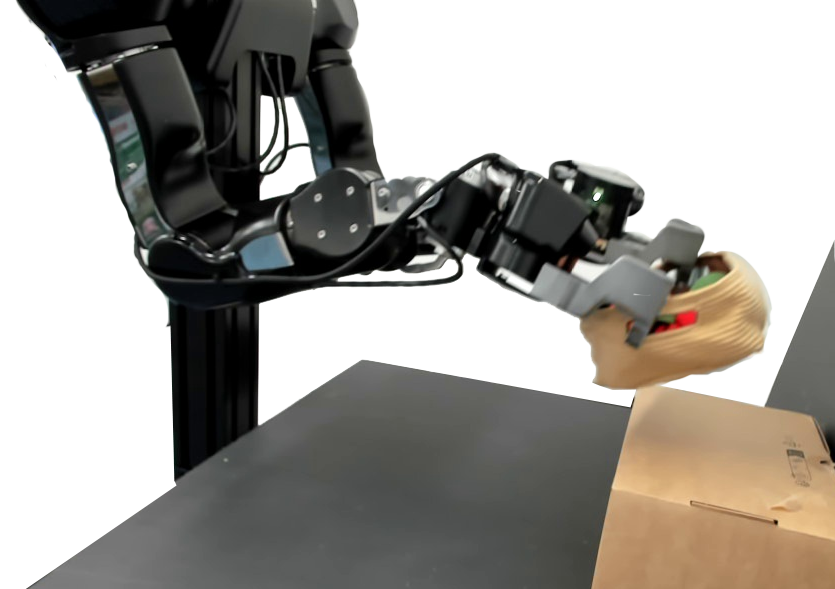}
            {0.505\columnwidth}{-0.5733\columnwidth}{0.2425\columnwidth}{0}{0}{0}{0}
        \collageTile{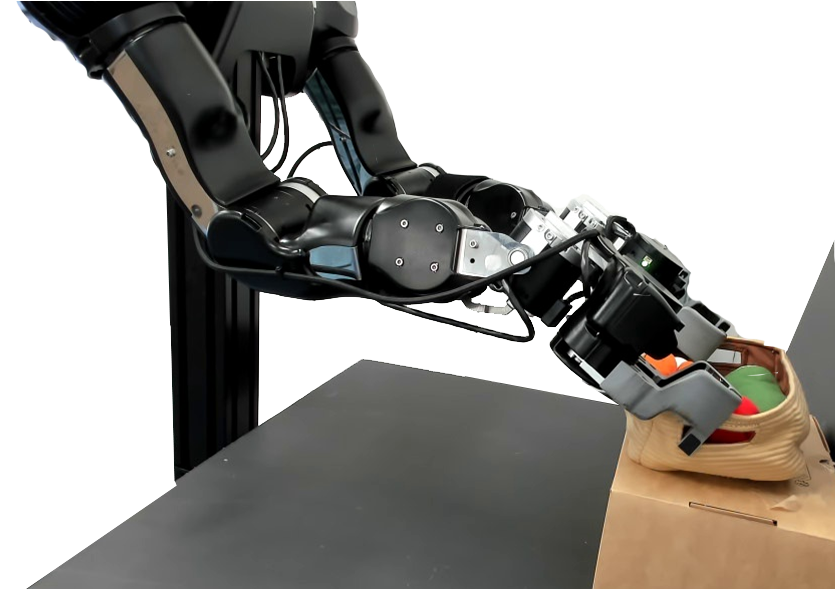}
            {0.7575\columnwidth}{-0.5733\columnwidth}{0.2425\columnwidth}{0}{0}{0}{0}
        \foreach \x/\y/\direction/\rowcolor in {0.5/-0.2848/1/collageyellow, 0.7525/-0.2848/1/collageyellow,
            0.2095/-0.4789/-1/collagepeach, 0.424/-0.4789/-1/collagepeach, 0.6385/-0.4789/-1/collagepeach,
            0.5/-0.6588/1/collagemint, 0.7525/-0.6588/1/collagemint} {
            \begin{scope}[shift={(\x\columnwidth,\y\columnwidth)}, xscale=\direction]
                \path[fill=\rowcolor, draw=black!20, line width=0.25pt, line join=round]
                    (-4pt,-1.6pt) -- (0pt,-1.6pt) -- (0pt,-4.5pt) --
                    (4pt,0pt) -- (0pt,4.5pt) -- (0pt,1.6pt) -- (-4pt,1.6pt) -- cycle;
            \end{scope}
        }
    \end{tikzpicture}
    \vspace*{-0.5ex}
    \captionof{figure}{WARM-T retargets 3D human pose to robot pose via a virtual model to enable low latency full arm teleoperation across different robot platforms and tasks.}
    \label{fig:teaser}
    \vspace*{-2.5ex}
\end{figure}

Robot arm teleoperation methods can generally be divided into two categories: joint-to-joint mapping between leader and follower arms, and end-effector pose mapping \cite{teamALOHA2Enhanced2024, wuGELLOGeneralLowCost2024, kwonPAPRLEPlugAndPlayRobotic2026}. Joint-to-joint mapping directly transfers joint-space signals from a leader device to the follower arm, offering minimal latency and computational overhead. However, it requires a duplicate or kinematically equivalent leader mechanism, limiting its adaptability across different robot morphologies. Furthermore, teleoperating redundant arms requires the operator to physically manipulate additional joints, such as the elbow, to control the null space of the arm\cite{wuGELLOGeneralLowCost2024}. In contrast, end-effector mapping approaches infer the robot's joint configuration through inverse kinematics (IK) based on the operator's hand pose, allowing greater adaptability across robot morphologies. However, this introduces computational overhead and, in redundant arms, artificial constraints are often imposed on the joint configuration to guide the IK solver towards sensible solutions \cite{liuFACTRForceAttendingCurriculum2025a}. Consequently, these approaches do not afford the operator direct control over the arm's null space. Thus, there remains a need for a teleoperation method that enables direct whole-arm control while retaining computational efficiency and adaptability across different robot morphologies.

In this work, we propose a whole-arm teleoperation method that directly maps the human arm posture to joint space torque commands. We leverage Virtual Model Control and bridges human and the robot morphology using virtual springs and dampers, enabling direct conversion from human pose to robot joint torque commands without solving inverse kinematics. By spreading the virtual components along the robot body, the robot continuously attempts to closely match the whole-arm pose of the human with kinematically feasible configurations regardless of the robot morphology. Overall, our method offers 4 major advantages over existing teleoperation methods:

\begin{enumerate}
    \item \textbf{Whole-arm manipulation}, allow controlling articulation of the whole robot arm, including the null space.
    \item \textbf{Embodiment Agnostic}, Mapping to different embodiments with a single heuristic.
    \item \textbf{Low Latency Compliant Control}, Avoids inverse kinematics and allows high-frequency joint torque control while remaining dynamically compliant in contact rich tasks.
    \item \textbf{Enhanced Data Collection}, The human pose trajectory can be played back to complete the task with altered parameters creating a unique open-loop policy and diversifying data collection without additional human teleoperation.
\end{enumerate}

\section{Background \& Related Work}

\subsection{Whole-arm Teleoperation}

In recent years, teleoperation has gained considerable attention as an effective approach for gathering large-scale data to train robotic foundation models \cite{wuGELLOGeneralLowCost2024,oneillOpenXEmbodimentRobotic2024}. All teleoperation systems can be decomposed into 3 distinct components: a leader device, the mapping algorithm, and a follower device. The leader device produces a signal for the desired motion of the robot, the mapping algorithm translates this signal to robot joint space control commands, such as joint position or joint torque, then the follower device executes the joint space commands to produce the desired motion in task space. There are generally two categories of approaches: joint-to-joint mapping and end-effector mapping.

Joint-to-joint mapping algorithms apply the joint positions of the leader device directly onto the follower robot arm without any processing. In \cite{teamALOHA2Enhanced2024, cadeneLeRobotOpensourceLibrary2026}, a duplicate robot arm is used as the leader device to teleoperate the follower robot, resulting in ``isomorphic'' teleoperation. In \cite{wuGELLOGeneralLowCost2024, kwonPAPRLEPlugAndPlayRobotic2026, liuFACTRForceAttendingCurriculum2025a}, the leader device cost is significantly reduced by constructing a kinematically-equivalent, scaled down structure of the follower arm, resulting in an ``isomorphic up to scale" teleoperation. For both cases, the human operator controls the posture of the follower arm by moving the end-effector of the leader arm to the desired pose. For redundant robot morphologies, \cite{liuFACTRForceAttendingCurriculum2025a} and \cite{kwonPAPRLEPlugAndPlayRobotic2026} resolve the full arm posture by formulating auxiliary control input to the leader arm that can keep the arm in a desirable posture rather than allowing the human to teleoperate the null-space. In contrast, \cite{wuGELLOGeneralLowCost2024} requires the use of a second hand to physically move the elbow in order to teleoperate the null space, resulting in increased human effort and making bi-manual teleoperation difficult. Additionally, this approach does not scale to multiple robots, as each robot morphology requires its own leader device.

For a more generalised approach capable of operating heterogeneous follower arms, solutions fall back to mapping the end-effector pose from leader to follower, avoiding any complications arising from any morphology differences (anisomorphism) between leader and follower. DexPilot \cite{handaDexpilotVisionbasedTeleoperation2020} utilizes Riemannian Motion Policies to generate collision-free joint-level acceleration commands that follow the end-effector pose. Alternatively, AnyTeleop \cite{qinAnyTeleopGeneralVisionBased2023} formulates the joint-level motion generation problem as a GPU-accelerated kinematic trajectory optimization problem given an end-effector pose. Despite the scalability towards heterogeneous follower robots, these approaches focus on the end-effector, precluding direct real-time manipulation of the robot's posture and requiring additional components with certain assumptions to compute joint-level signals for the whole-body.

Our approach tackles the anisomorphism problem by bridging the different morphologies between the human arm and any redundant robot arms using virtual mechanical components. We use a single heuristic to map human poses to different robot morphologies and enable continuous whole-arm operation including both the end-effector and the null space. By leveraging Virtual Model Control, joint torque signals can be derived using only forward kinematics, which requires a single matrix multiplication and is hence computationally efficient. Table \ref{tab:teleop_comparison} summarises the key difference between the teleoperation methods and highlights the strength of our solution.

\begin{table}
\vspace{2mm}
\caption{Comparison of existing teleoperation systems}
\label{tab:teleop_comparison}
\centering
{\scriptsize
\setlength{\tabcolsep}{2pt}
\begin{tabularx}{\columnwidth}{
    >{\centering\arraybackslash}l|
    *{4}{>{\centering\arraybackslash}X}
}
\toprule
\textbf{Paper} & \textbf{Whole-arm\newline operation} & \textbf{Anisomorphic\newline Retarget} & \textbf{Heterogeneous\newline Followers} & \textbf{Compliance} \\
\midrule
DexPilot \cite{handaDexpilotVisionbasedTeleoperation2020} & \xmark & \xmark & \xmark & \xmark \\
AnyTeleop \cite{qinAnyTeleopGeneralVisionBased2023} & \xmark & \xmark & \cmark & \xmark \\
ALOHA \cite{teamALOHA2Enhanced2024} & \xmark & \xmark & \xmark & \xmark \\
GELLO \cite{wuGELLOGeneralLowCost2024} & \xmark & \xmark & \cmark & \xmark \\
PAPRLE \cite{kwonPAPRLEPlugAndPlayRobotic2026} & \xmark & \cmark & \cmark & \xmark \\
FACTR \cite{liuFACTRForceAttendingCurriculum2025a} & \xmark & \xmark & \xmark & \xmark \\
\midrule
\rowcolor{gray!20}
WARM-T (ours) & \cmark & \cmark & \cmark & \cmark \\
\bottomrule
\end{tabularx}
}
\end{table}

\begin{figure*}[t!]
    \centering
    \resizebox{0.98\textwidth}{!}{
    \input{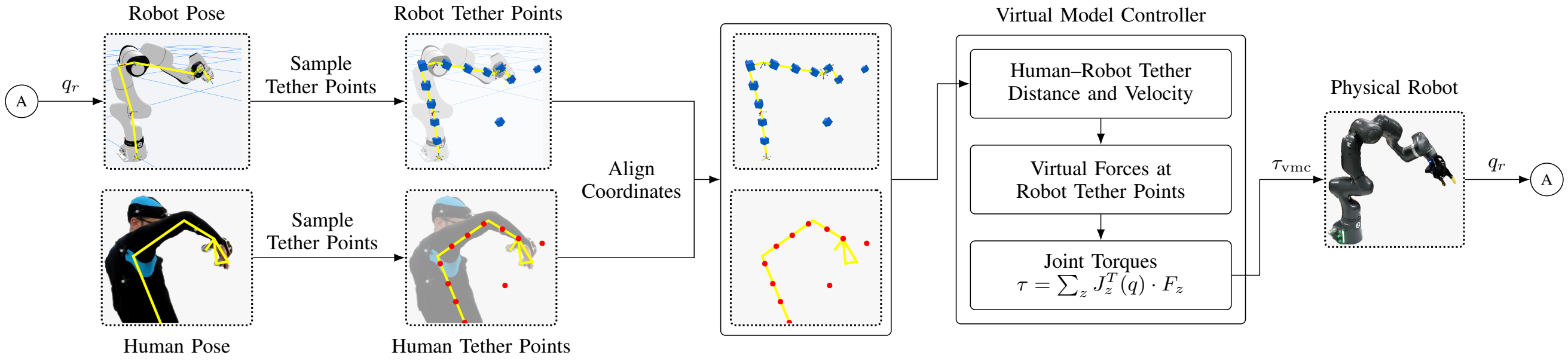}}
    \caption{Overview of WARM-T: tether points are sampled across the captured human arm pose and the robot arm pose. Tether points between the two poses are connected by a virtual model controller to compute torque commands that move the robot towards the human arm pose.}
    \label{fig:block_diagram}
\end{figure*}

\subsection{Virtual Model Control}

Virtual Model Control (VMC), proposed in \cite{pratt1997virtual}, is a technique to control robots by imposing virtual forces via virtual mechanical components, such as springs, dampers, and joints. Its strength lies in the ability to leverage human mechanical intuition and task-specific knowledge in the controller design process. Once designed, the mechanical system can be simulated to determine the desired virtual forces acting on the robot and derive joint torques to drive the motors. Since its inception, VMC has been successfully applied to a wide range of robotic systems, from bipedal \cite{pratt1997virtual} and quadruped \cite{winklerPathPlanningForcebased2014a,chenVirtualModelControl2020, torielliTelePhysicalOperationRemoteRobot2022} locomotion to various manipulation tasks, such as reaching into objects \cite{zhangVirtualModelControl2024}, vegetable cutting \cite{zhangPeriodicRobustRobotic2025}, laparoscopic surgery \cite{larbyOptimalVirtualModel2025}, and object handovers \cite{farisVirtualMechanicalInteraction2026}.

To date, VMC has not been used in teleoperation application despite its significant advantages:

\begin{enumerate}
    \item \textbf{Stability}: VMC uses passive virtual components that are either energy-neutral or dissipative. The resulting system is inherently stable.
    \item \textbf{Compliance}: The system maintains equilibrium whenever virtual forces sum to zero, rather than enforcing rigid joint positions.
    \item \textbf{Low Latency}: By utilizing pre-calculated Jacobians and direct forward kinematics instead of iterative optimization for IK, the system achieves the low-latency response necessary for real-time teleoperation.
    \item \textbf{Generalizability}: Control parameters are derived directly from standard kinematic models without requiring the complex inertial characterization or extensive calibration typically associated with dynamic model-based control methods.
\end{enumerate}

\section{Methodology}

\subsection{System Overview}

Our teleoperation system translates human pose landmarks in 3D Cartesian coordinates to joint torque commands in the robot joint space. During setup, tether points are sampled along the length of both the human arm and robot arm. Subsequently, corresponding points on the robot and the human arm are connected with virtual springs and dampers. When the human arm moves, the virtual components are extended, exerting virtual force on the robot at each tether point, which in turn generates joint torques through the virtual model controller. This torque is executed by the robot such that the robot follows the human arm pose. These steps are summarized in Fig. \ref{fig:block_diagram}.

\begin{figure}[t!]
    \centering
    \resizebox{0.9\columnwidth}{!}{
    \input{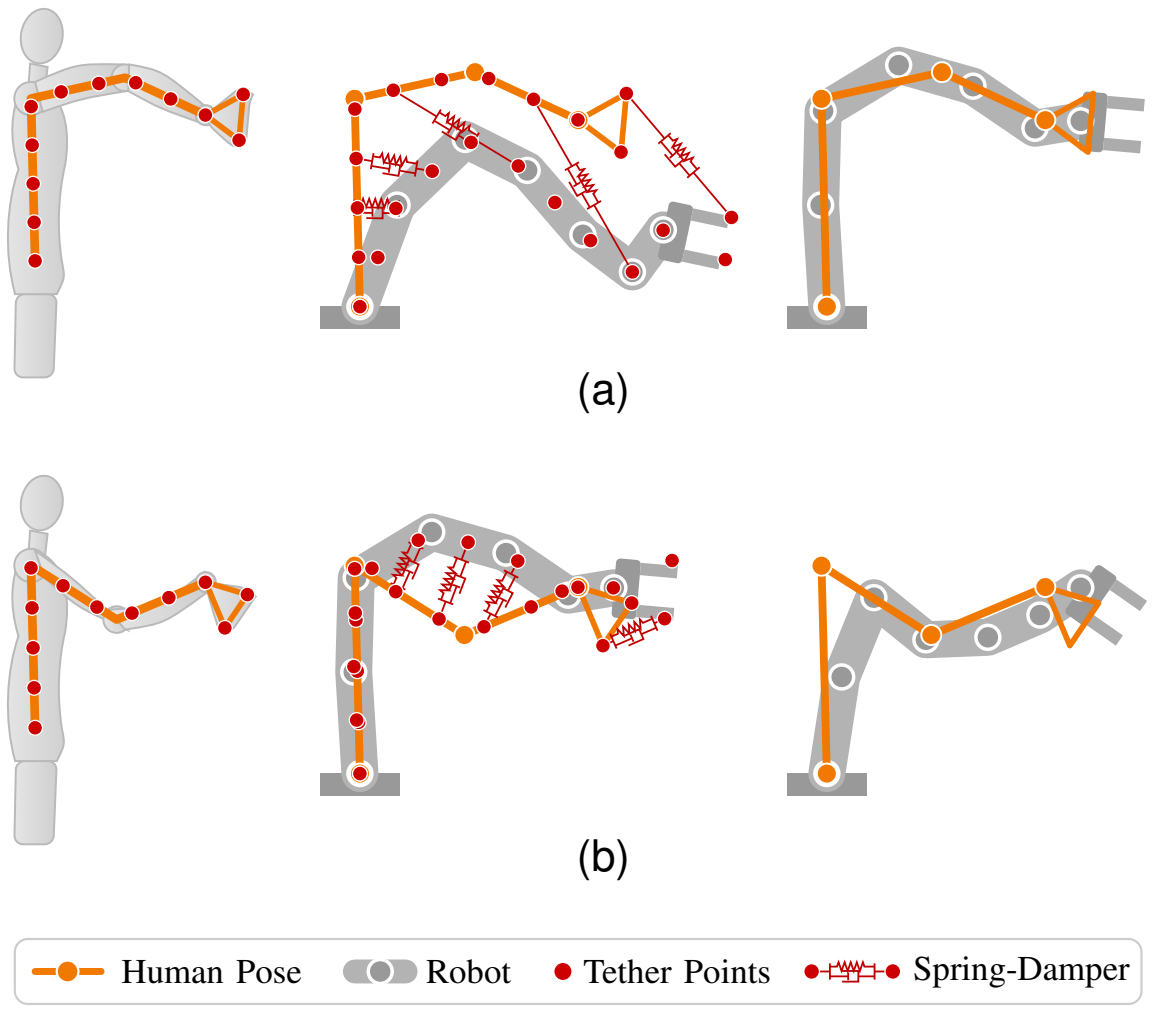}}
    \caption{Heuristic to connect robot arm to human arm with 10 tether points spread along the body and 2 points responsible for end-effector orientation. Two different configurations are shown in (a) and (b) with the corresponding change in the robot pose. Each pair of human-robot tether points is connected by a spring and a damper; a few are shown here for illustration.}
    \label{fig:virtual_model}
\end{figure}

\subsection{VMC for Whole-Arm Control}

In VMC, each virtual component exerts a force on the robot body in the Cartesian space. Cartesian coordinates of any point on the robot arm ${z}$ can be expressed as a function of the joint angles ${q}$, namely
\begin{equation}
    z = h_z(q)
\end{equation}
where $h$ can be constructed from the forward kinematics of the robot arm.
Then the Jacobian is defined as the partial derivative:
\begin{equation}
    J_z(q) = \frac{\partial h_z(q)}{\partial q}
\end{equation}
% The Jacobian relates joint velocity with the Cartesian velocity of the point $z$:
% \begin{equation}
%     \dot{z} = \frac{\partial{h_z(q)}}{\partial t} = \frac{\partial h_z(q)}{\partial q} \cdot \frac{\partial{q}}{\partial{t}} = J_z(q) \cdot \dot{q}
% \end{equation}

When a virtual force is applied at point z in the Cartesian space ($F_z$), its resultant joint torques ($\tau_z$) can be computed through the principle of virtual work \cite{larbyOptimalVirtualModel2025}:
% \begin{align*}
%     \delta{W} &= F_z^T \cdot \delta{z} = \tau_z^T \cdot \delta{q} \\
%     F_z^T \cdot \dot{z} &= \tau_z^T \cdot \dot{q} = F^T \cdot J_z(q) \cdot \dot{q}
% \end{align*}
% The joint torques ($\tau_z$) can then be computed as:
\begin{equation}
    \tau_z = J_z^T(q) \cdot F_z
\end{equation}
In a system with multiple forces applied at multiple points, the joint torques can be computed by summing the contributions from each point:
\begin{equation}
    \tau = \sum_{z} J_z^T(q) \cdot F_z
\end{equation}
Note that the Jacobian needs to be constructed for each attachment point $z$ on the robot arm, which can be automated given a kinematics model of the robot arm.

To teleoperate a robot arm, we connect the human arm pose to the robot pose through a virtual mechanism. The human body from its hip to the wrist and the robot body from its base to its wrist are each discretized into $N$ equally distributed points, as well as two more points extended away from the human hand and robot wrists to enable end-effector orientation control. The discretized human pose is aligned with the robot pose after matching their frame of reference. A spring and a damper connect each pair of points. As the human arm moves, the springs/dampers are extended exerting virtual forces on the robot body. To prevent the human operator from exerting too much force on the robot, each spring follows a non-linear force profile that saturates its generated force as the displacement increases:
\begin{equation}
    \label{eq:force_profile}
    \textbf{F}_{zs} = \bar{F}_{{zs}} \tanh\!\left(\frac{k_{zs}|\textbf{z}|}{\bar{F}_{{zs}}}\right)\frac{\textbf{z}}{|\textbf{z}|}
\end{equation}
where $\bar{F}_{{zs}}>0$ is the maximum force exerted by the spring and $k_{zs}>0$ is its stiffness (we take the limit $\textbf{F}_{zs}=0$ if $\textbf{z}=0$). The damper follows the linear form
\begin{equation}
\textbf{F}_{zd} = c\dot{\textbf{z}}.
\end{equation}
where $c>0$ is the damping coefficient.

Human motion extends the springs, exerting virtual forces on the robot which are in turn converted into motor driving torques by the virtual model controller. Applying this torque results in the robot moving to reduce the spring extension aligning with the human pose. As the forces are distributed along the whole length of the robot arm, the robot can achieve smooth whole-arm teleoperation. Null-space control emerges naturally from this distributed formulation. As the human moves their elbow, forces are exerted on the corresponding points on the robot arm, resulting in torque being applied only to the relevant joints, moving the elbow without affecting the end-effector. Fig. \ref{fig:virtual_model} illustrates two examples of the robot attempting to match the human arm pose as a result of the controller forces.

\subsection{Aligning Human and Robot Coordinates}

To align the human and robot coordinates, we apply a 3D Herbert transform with 7 parameters: 3 for translation of origin, 3 for rotation, and 1 for uniform scaling.

The z-axis of the human coordinate system is assumed to be aligned with the z-axis of the robot. Hence, the rotation in the x and y axes are assumed to be zero. Where the mocap system defines coordinate system differently, the necessary rotation is applied manually to align the z-axes before subsequent processing.

The human's origin is defined at the left hip for left-hand side and right hip for right-hand side. The robot's origin is defined at robot\_base of its kinematic tree. The translation in the herbert transform is then the vector from human origin to robot origin in world coordinates.

Once the z and origin alignment is established, we estimate the human arm length by integrating from the hip to shoulder to elbow and to wrist. The length of the robot is obtained similarly by integrating along the kinematic chain. The ratio between the two lengths provide the scaling factor.

Finally, rotation around the z-axis is estimated by minimizing the distance between human wrist position and robot end-effector base. This is done once before teleoperation starts.

\section{Experimental Setup}

% TODO: Explain the experimental setup, including the robots used, the tasks performed, and the metrics for evaluating teleoperation performance.

\subsection{Human pose capture}

Human pose was captured using two alternative methods, both of which served the same purpose and were used interchangeably: OptiTrack and FreeMoCap. OptiTrack uses infrared-reflective markers tracked by an array of calibrated infrared cameras. It uses proprietary software to reconstruct the 3D human pose from the tracked markers. FreeMoCap is an open-source, marker-less system that uses multiple commodity USB webcams with a pose estimation model to capture 2D human body landmarks and reconstructs the 3D human pose through triangulation. While FreeMoCap offers a low-cost and accessible alternative, OptiTrack provides higher pose-tracking accuracy at substantially greater cost.

The tracked human skeleton is mapped into mediapipe human skeleton format to ensure consistency and compatibility with downstream processing and control algorithms. The resulting skeletal landmarks are published as a ROS 2 topic.

\subsection{Robot Platforms}

\begin{figure}[t]
    \vspace{2mm}
    \centering
    \includegraphics[height=60pt]{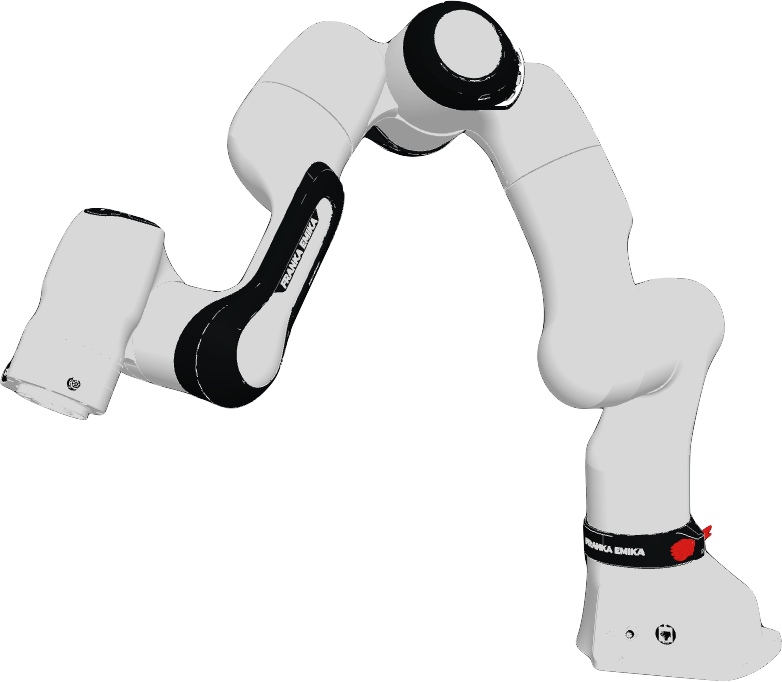}
    \hspace{10pt}
    \includegraphics[height=60pt]{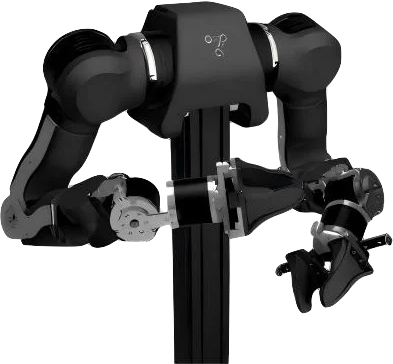}
    \hspace{10pt}
    \includegraphics[height=60pt]{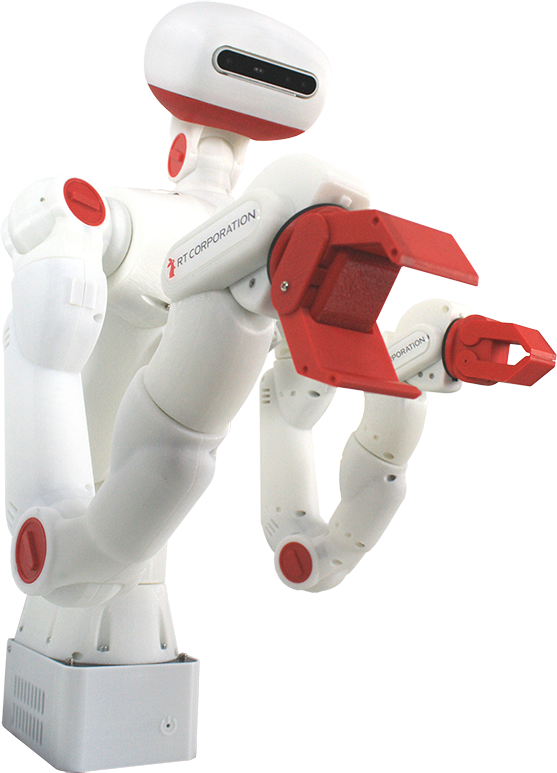}
    \caption{The three robot platforms used in our experiments: Franka FR3 (left), OpenArm (middle), and Sciurus17 (right).}
    \label{fig:robot_platforms}
\end{figure}

\begin{figure*}[t]
    \centering
    \vspace{2mm}

    \begin{subfigure}[b]{0.32\textwidth}
        \centering
        \begin{taskbox}{taskgreen}\centering
        \scriptsize{\textbf{(a) Peg retrieval from deep cupboard}}

        \vspace{2mm}

        \insetPhoto{cropped/task_d_peg_retrieval_0.png}{cropped/task_d_peg_retrieval_in_hand_0.png}{0.42}{0.5mm}{0.5mm}%
        \insetPhoto{cropped/task_d_peg_retrieval_1.png}{cropped/task_d_peg_retrieval_in_hand_1.png}{0.42}{0.5mm}{0.5mm}%
        \insetPhoto{cropped/task_d_peg_retrieval_2.png}{cropped/task_d_peg_retrieval_in_hand_2.png}{0.42}{0.5mm}{0.5mm}
        \end{taskbox}
        \phantomsubcaption
        \label{fig:franka_peg_retreival}
    \end{subfigure}
    \hfill
    \begin{subfigure}[b]{0.32\textwidth}
        \centering
        \begin{taskbox}{taskpurple}\centering
        \scriptsize{\textbf{(b) Cable retrieval from bag on high shelf}}

        \vspace{2mm}

        \includegraphics[width=0.32\linewidth]{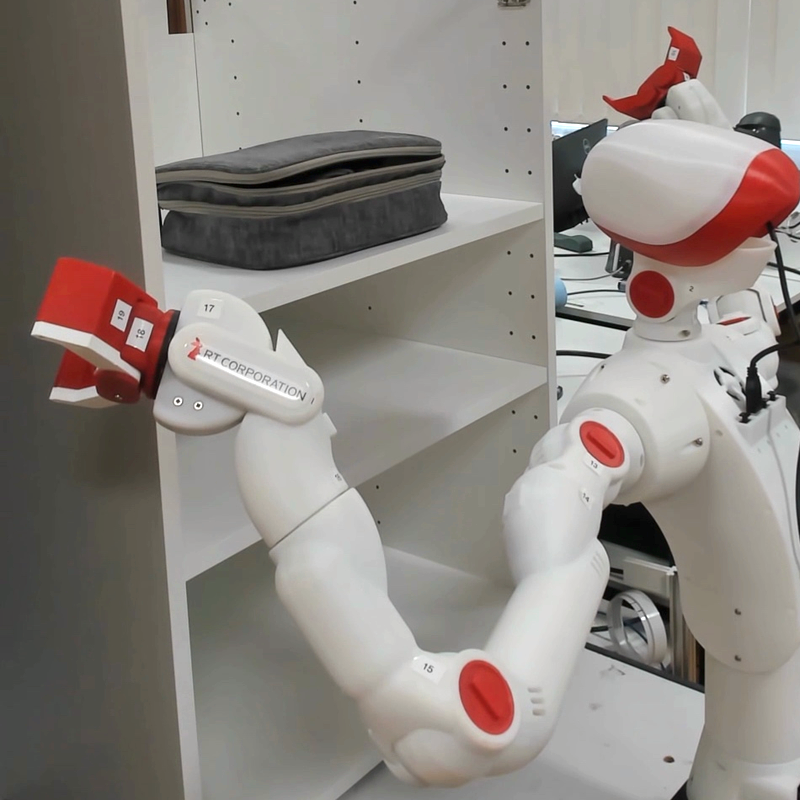}
        \includegraphics[width=0.32\linewidth]{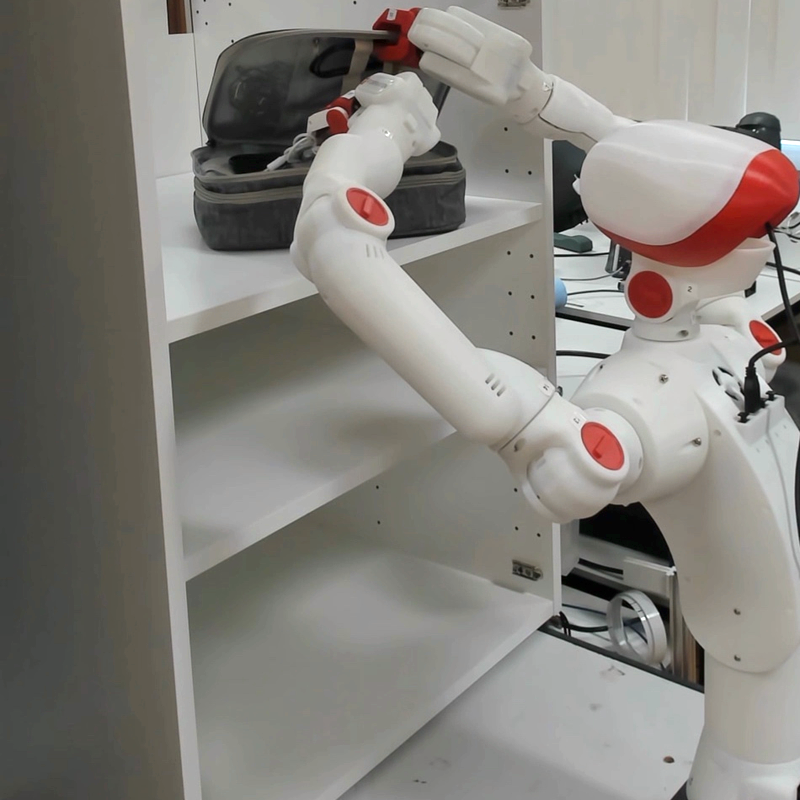}
        \includegraphics[width=0.32\linewidth]{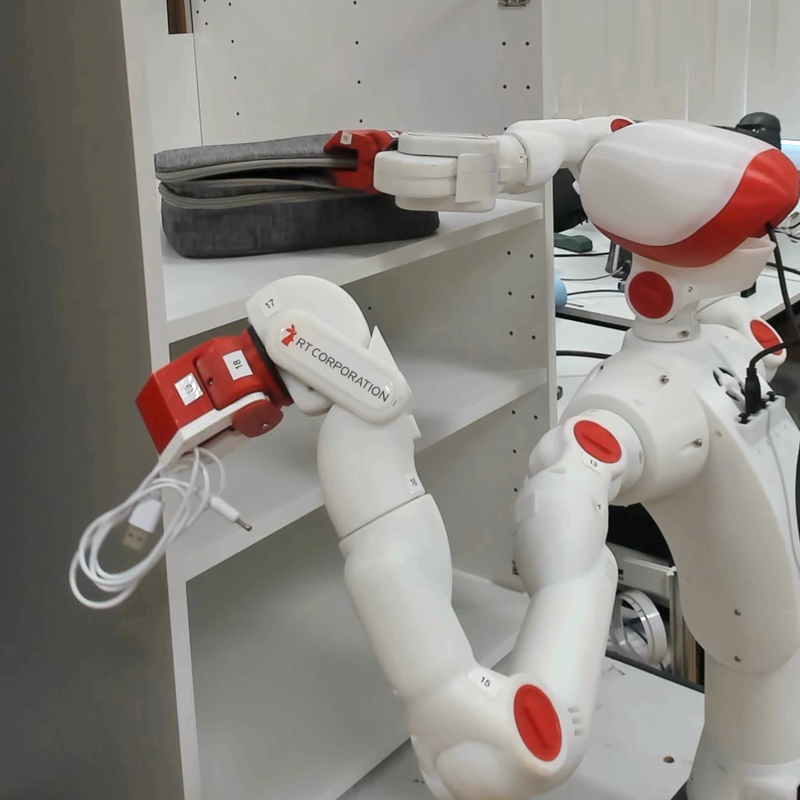}
        \end{taskbox}
        \phantomsubcaption
        \label{fig:sciurus_usb_from_bag}
    \end{subfigure}
    \hfill
    \begin{subfigure}[b]{0.32\textwidth}
        \centering
        \begin{taskbox}{taskpink}\centering
        \scriptsize{\textbf{(c) Coordinated retrieval from elbow}}

        \vspace{2mm}

        \includegraphics[width=0.32\linewidth]{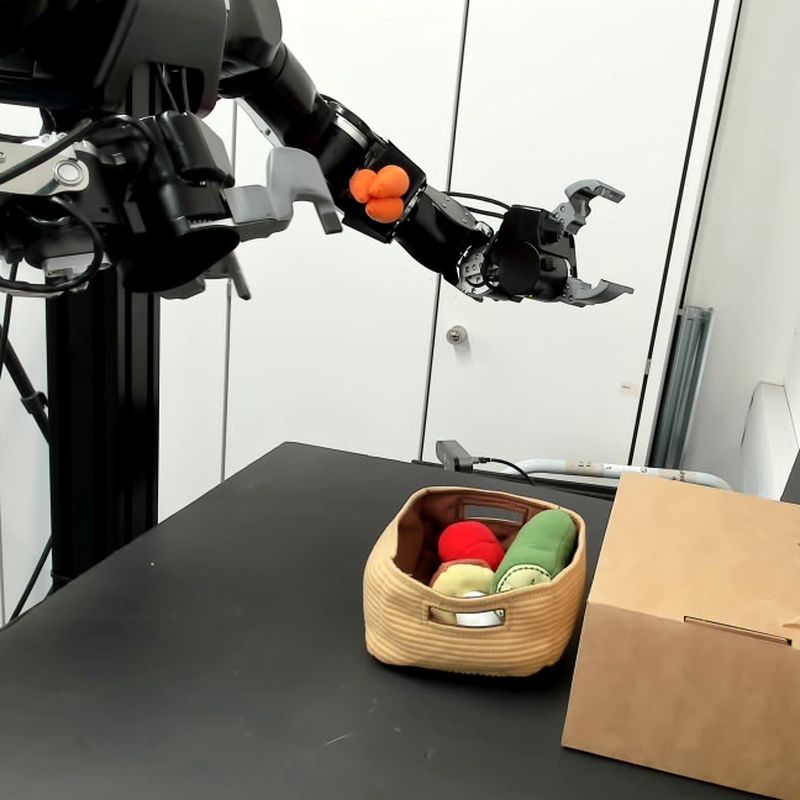}
        \includegraphics[width=0.32\linewidth]{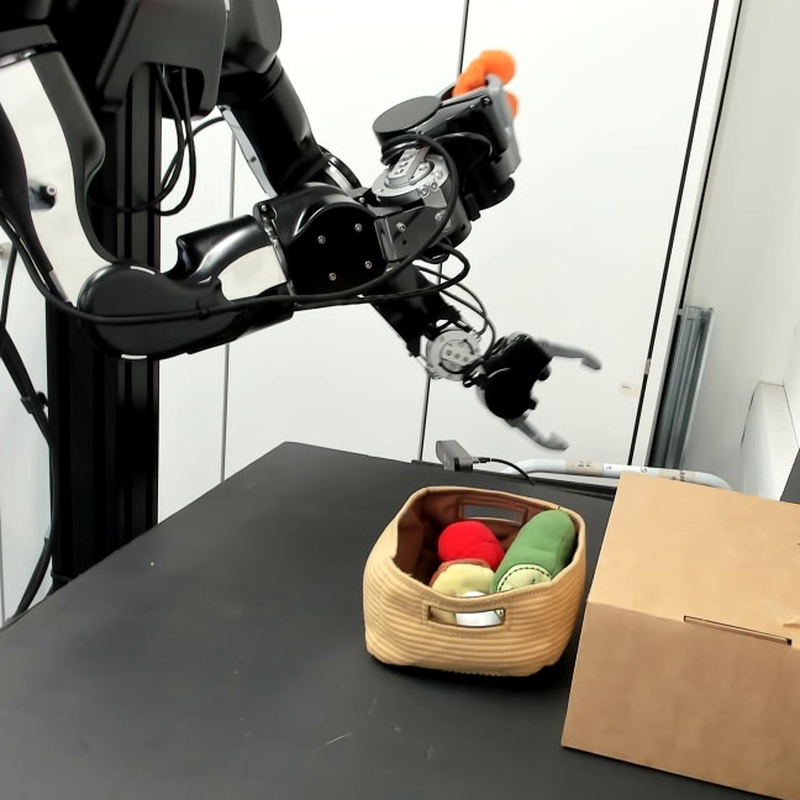}
        \includegraphics[width=0.32\linewidth]{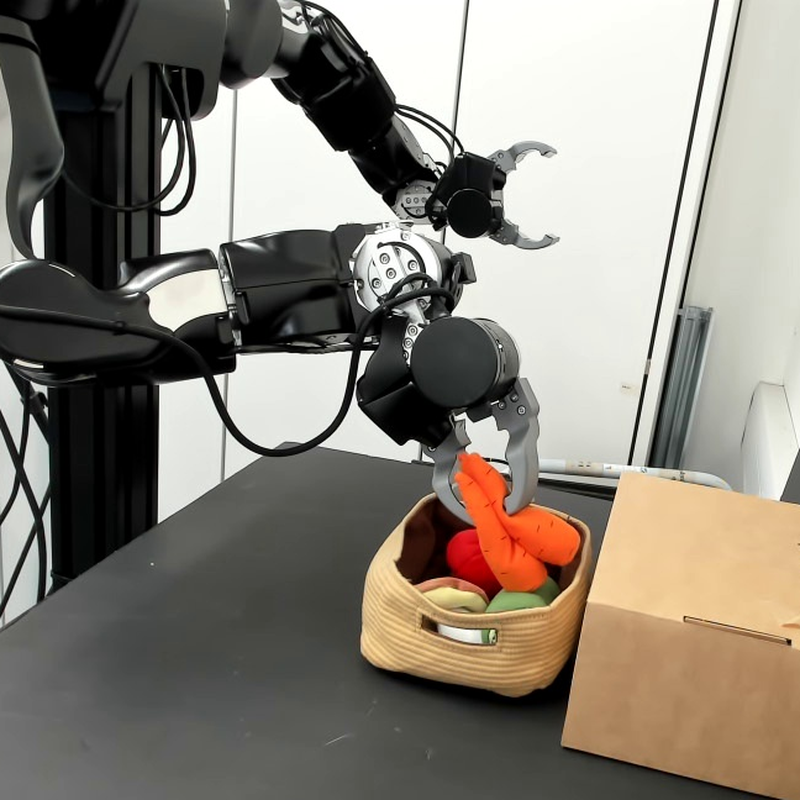}
        \end{taskbox}
        \phantomsubcaption
        \label{fig:openarm_elbow_retrieval}
    \end{subfigure}

    \vspace{1mm}

    \begin{subfigure}[b]{0.32\textwidth}
        \centering
        \begin{taskbox}{taskgreen}\centering
        \scriptsize{\textbf{(d) Elbow box holding}}

        \vspace{2mm}

        \includegraphics[width=0.32\linewidth]{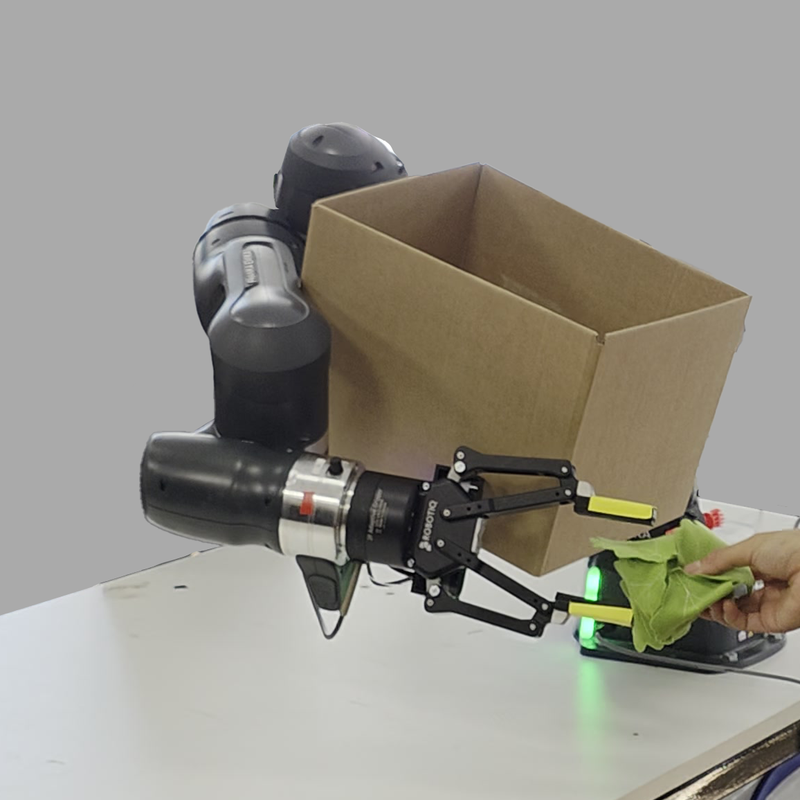}
        \includegraphics[width=0.32\linewidth]{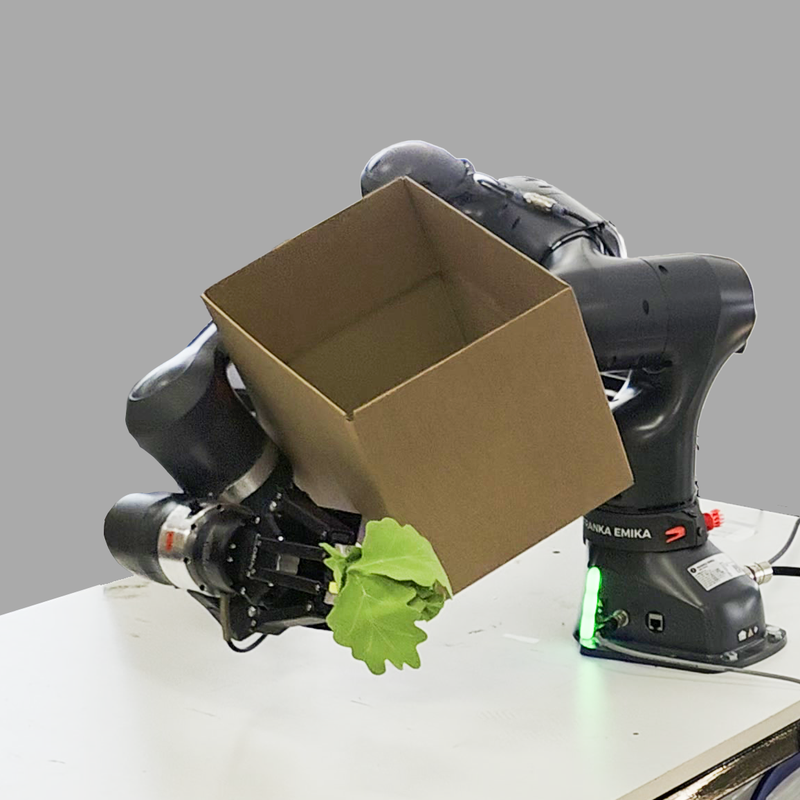}
        \includegraphics[width=0.32\linewidth]{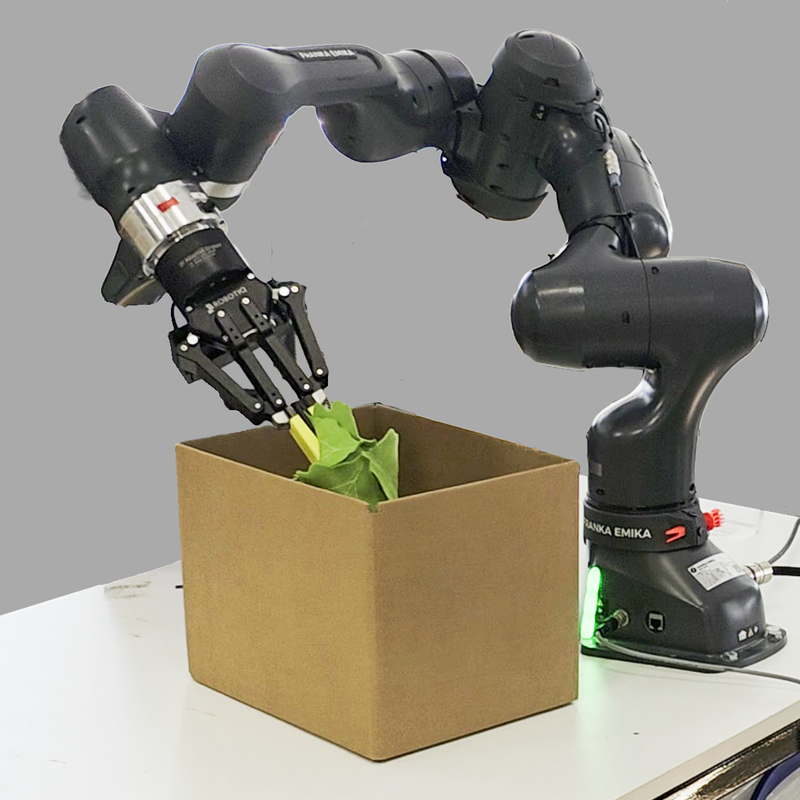}
        \end{taskbox}
        \phantomsubcaption
        \label{fig:franka_holding_box_with_elbow}
    \end{subfigure}
    \hfill
    % Placeholder duplicates of Tasks 1 and 2 for layout preview
    \begin{subfigure}[b]{0.32\textwidth}
        \centering
        \begin{taskbox}{taskpurple}\centering
        \scriptsize{\textbf{(e) Untangling cable from deep box}}

        \vspace{2mm}

        \includegraphics[width=0.32\linewidth]{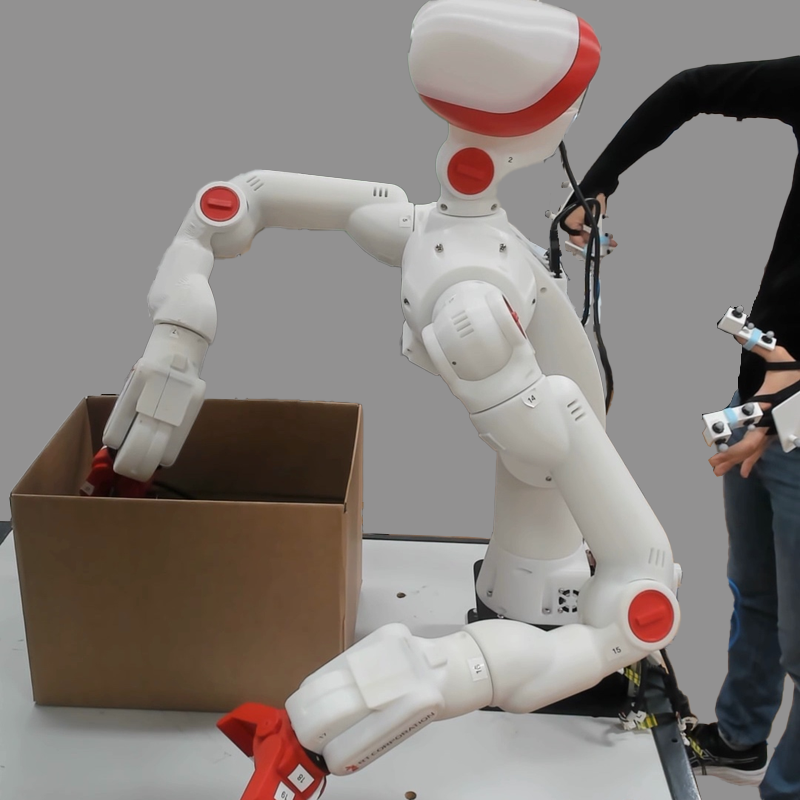}
        \includegraphics[width=0.32\linewidth]{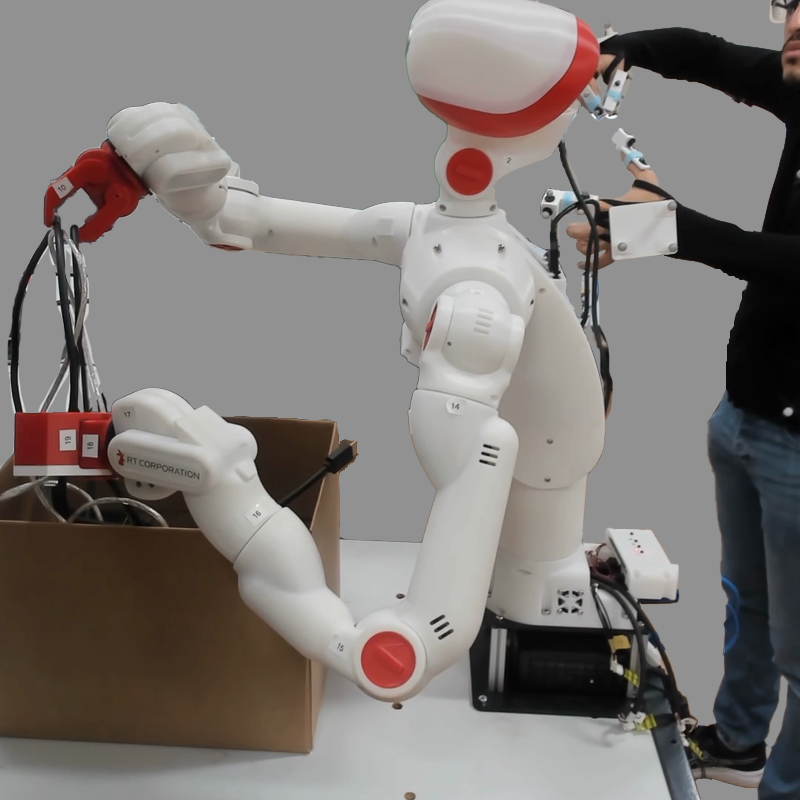}
        \includegraphics[width=0.32\linewidth]{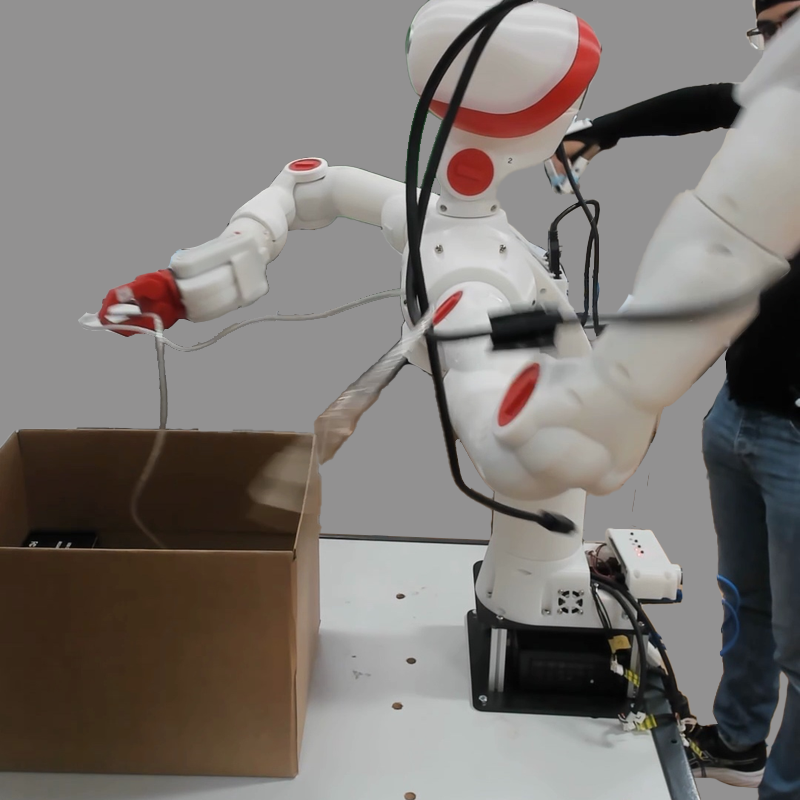}
        \end{taskbox}
        \phantomsubcaption
        \label{fig:sciurus_untangle_cable}
    \end{subfigure}
    \hfill
    \begin{subfigure}[b]{0.32\textwidth}
        \centering
        \begin{taskbox}{taskpink}\centering
        \scriptsize{\textbf{(f) Bi-manual basket lifting}}

        \vspace{2mm}

        \includegraphics[width=0.32\linewidth]{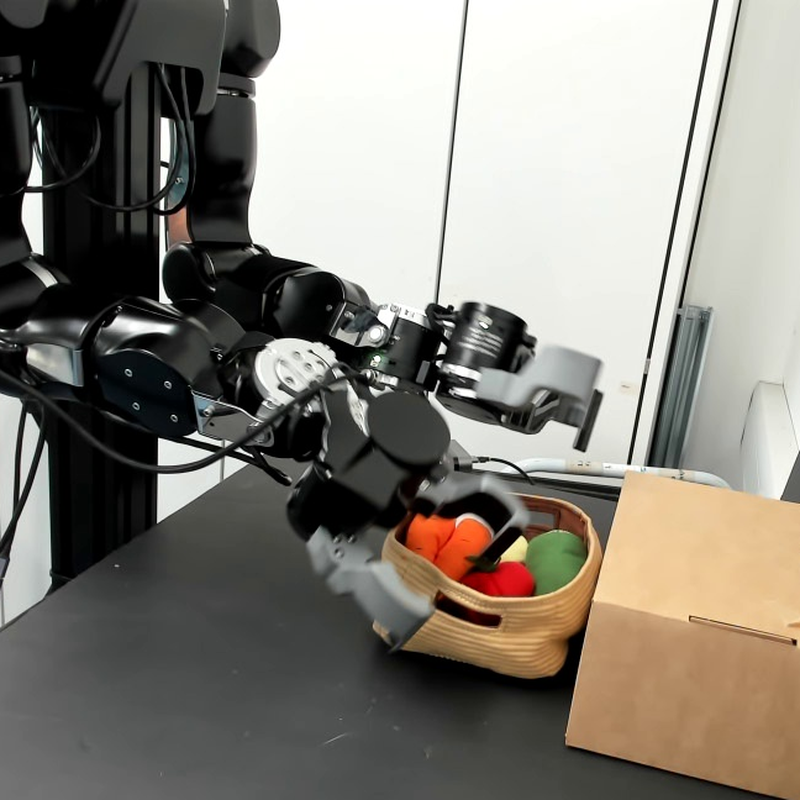}
        \includegraphics[width=0.32\linewidth]{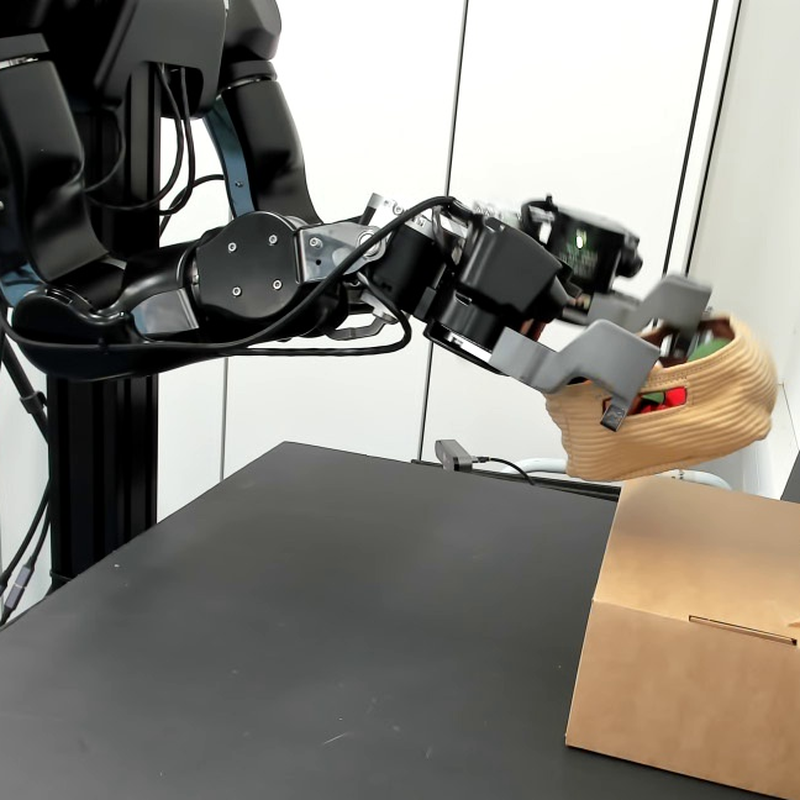}
        \includegraphics[width=0.32\linewidth]{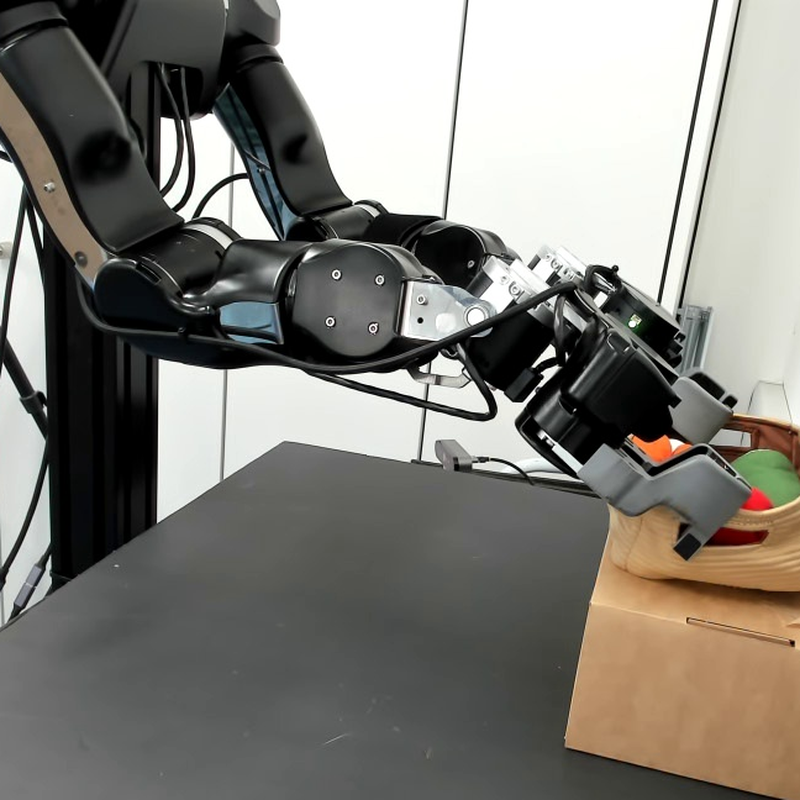}
        \end{taskbox}
        \phantomsubcaption
        \label{fig:openarm_basket}
    \end{subfigure}

    \caption{Demonstrations of whole-arm manipulation across six tasks on three robot platforms. Each task is illustrated with representative frames showing the robot's execution. Recording of the tasks can be found in the supplementary video.}
    \label{fig:whole_arm_manipulation}
\end{figure*}

Three robotic platforms are used in our experiments, as shown in Fig.~\ref{fig:robot_platforms}. The Franka Research 3 (FR3) is a 7-DOF robotic arm equipped with joint torque sensors, enabling direct torque feedback and precise torque control. It has a rated payload capacity of 3~kg and is fitted with a Robotiq 2F-140 gripper as the end-effector. OpenArm 2.0 is a bimanual desktop manipulation platform comprising two 7-DOF arms, each with a reach of approximately 600~mm and a rated payload capacity of 4.1~kg. Sciurus17 is another bimanual manipulation platform equipped with two 7-DOF arms. Its predominantly plastic construction results in a lightweight design, with a total robot mass of approximately 6~kg and a payload capacity of 0.5~kg per arm.

All three platforms are integrated with ROS~2 for communication and torque-control implementation. The FR3 leverages its built-in joint torque sensors to provide direct torque feedback, whereas OpenArm 2.0 and Sciurus17 rely on motor-current measurements and model-based estimation to infer joint torques.

Different VMC parameters are employed for each robot platform to account for their unique kinematic and dynamic characteristics, ensuring stable and responsive teleoperation performance. A summary can be seen in Table~\ref{tab:vmc_parameters}.

\begin{table}[t]
    \centering
    \caption{VMC parameters for different robot platforms}
    \label{tab:vmc_parameters}
    \begin{tabular}{lcccc}
        \Xhline{1pt}
        Parameter & FR3 & OpenArm 2.0 & Sciurus17 \\
        \hline
        Spring stiffness (N/m) & 40-500 & 125 & 10 \\
        Damping (N·s/m) & 5 & 2 & 0.8 \\
        No. of Tether Points & 10 & 15 & 10 \\
        \Xhline{1pt}
    \end{tabular}
\end{table}

\subsection{Teleoperation setup}

The retargeting algorithm is implemented as a dedicated ROS node that receives human skeletal landmarks as input and samples the tether points on the human arm, expressing their positions in the world coordinate frame. It also samples the corresponding attachment points on the robot arm, expressed in the respective robot joint frames. Since these attachment points are defined relative to the robot joints, they are sampled only once and remain fixed in their local coordinate frames while the transform between the joint frames are updated throughout the manipulation. In contrast, the world-frame positions of the human tether points are continuously updated based on the incoming skeletal landmarks.

The virtual model controller (VMC) is implemented as a separate ROS node that subscribes to the tether points published by the retargeting node and the robot joint states. Using the current joint states and forward kinematics, the controller computes the world-frame positions of the robot attachment points. It then calculates the relative position and velocity between the corresponding human tether points and robot attachment points to determine the virtual forces. These forces are mapped to joint torques using the transpose of the robot Jacobian. Finally, the resulting torque commands are transmitted to the robot's low-level controller to actuate the joints and drive the robot motion.

\subsection{System Latency}

We use a mix of direct timer measurements and cross-correlation of positional and torque signals at different stages of the pipeline to characterize the system latency for each stage of the system. The retarget-control latency of our algorithm is only 14 ms and is split between 2 asynchronous nodes: the retargeter and the virtual model controller.

The retargeter frequency is tied to the motion-capture (MoCap) system. OptiTrack operates at 120 Hz whereas FreeMoCap updates at 7.5 Hz, corresponding to an interval of approximately 133 ms. In both cases the retargeter is able to keep up with the frequency while running in a single thread on CPU only. The Franka robot, in contrast, updates its joint positions at 1 kHz. The virtual model controller (VMC) outputs torque commands also at 1 kHz, enabling it to provide timely torque commands to the robot and respond promptly to changes in the human pose.

\subsection{Experiment Overview}

We conduct experiments to showcase and evaluate 3 key capabilities of our system:

\begin{itemize}
    \item Whole-arm manipulation for advanced dexterity
    \item Tunable compliance and dynamics for contact-rich manipulation
    \item Enhanced data collection for policy learning
\end{itemize}

In section~\ref{sec:advanced_dexterity}, we focus on demonstrating the advanced dexterity enabled by whole-arm manipulation. We show how controlling the entire arm, rather than just the end-effector, allows the robot to perform tasks that would be challenging or impossible with traditional end-effector-based control.

In section~\ref{sec:compliance}, we show that the compliance and dynamics of our system can be tuned to facilitate safe and effective contact-rich manipulation. We show tasks where high and low compliance settings are beneficial for the successful execution.

In section~\ref{sec:data_collection}, we highlight how our system enhances data collection for policy learning. We show how to generate multiple demonstrations from one human demonstration. We further show a policy can be trained on the collected data to perform tasks autonomously.

\section{Advanced Dexterity through\\Whole-arm manipulation\label{sec:advanced_dexterity}}

% We demonstrate the advantages of whole body manipulation, which enables capabilities not possible with end-effector control.

\subsection{Reaching in tight spaces}

Putting an object into and retrieving from deep within a cupboard require careful control of the whole arm articulation to avoid collisions and ensure successful manipulation. If contact is made with the shelf or wall of the cupboard, the robot also needs to be compliant to safely interact with the environment. Hence, this task is impossible for traditional end-effector-based teleoperation.

\begin{figure}
    \vspace{2mm}
    \centering
    \includegraphics[width=0.7\columnwidth]{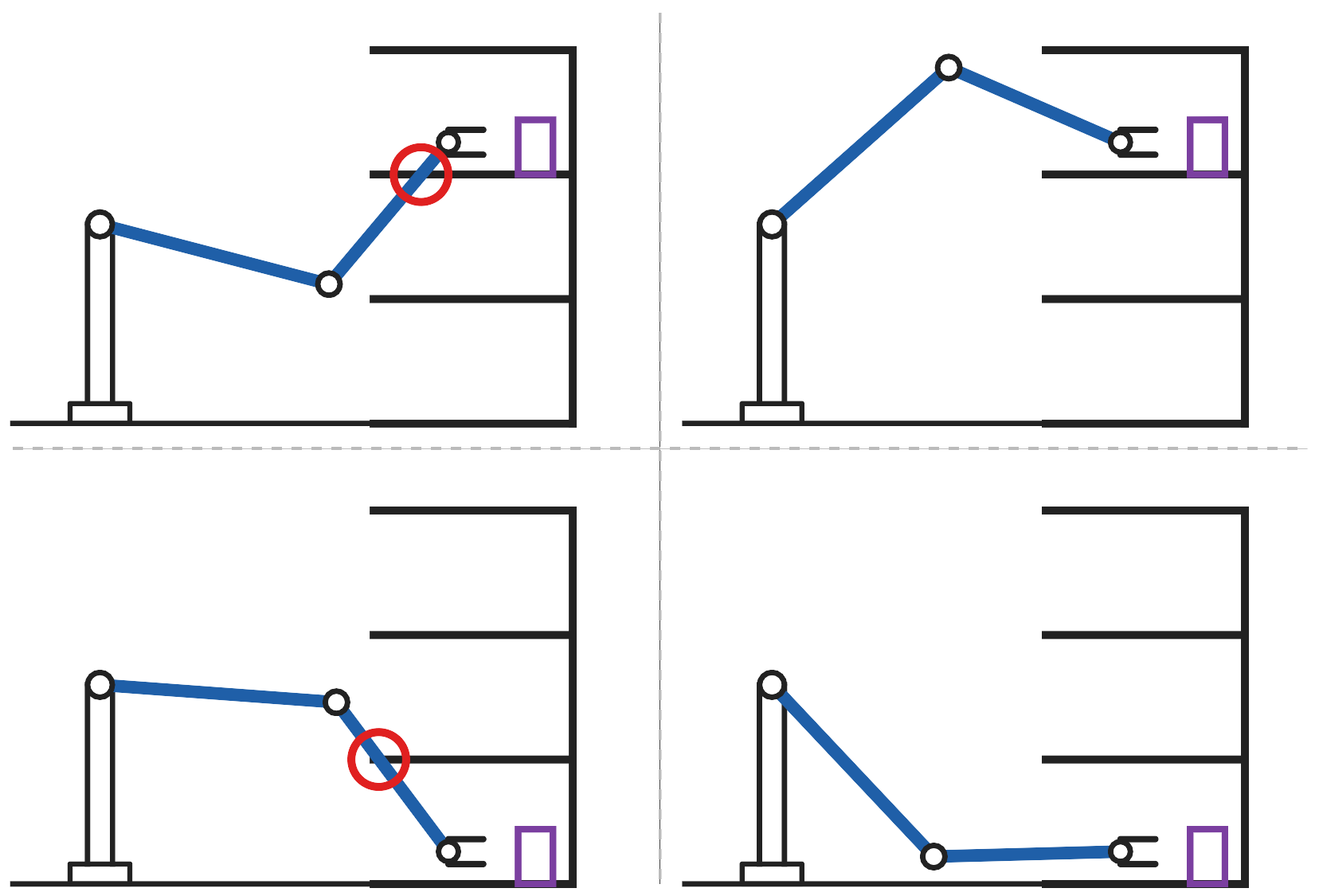}
    \caption{Reaching deep into a cupboard. With end-effector control only (left), the elbow is unconstrained, and the forearm hits the shelf when reaching the high shelf with a low elbow (top) or the low shelf with a raised elbow (bottom). Controlling the elbow (right) lets the arm reach the object (purple) in both cases. Red circles mark collisions.}
    \label{fig:shelf_elbow_illustration}
\end{figure}

Fig.~\ref{fig:franka_peg_retreival} shows a Franka arm retrieving a peg from the back of a cupboard. In Fig.~\ref{fig:sciurus_usb_from_bag}, a bi-manual sciurus robot retrieves a cable from a bag placed on a high shelf. The posture of the whole arm in both cases needs to be strictly controlled to avoid collision with the cupboard, as illustrated in Fig.~\ref{fig:shelf_elbow_illustration}.

\subsection{Manipulating with the elbow}

The elbow can be used to do direct manipulation and support tasks. We show a single Franka robot arm holding a box with its elbow while taking a toy being handed over from a human (Fig.~\ref{fig:franka_holding_box_with_elbow}). The elbow is controlled to contact and support the box. While leaving the wrist and end-effector free for further manipulation. The elbow is able to hold much larger items than the end-effector due to its size thus unlocking new manipulation capabilities.

\subsection{Bimanual elbow-arm coordination}

Bimanual coordination between 2 end-effectors can be readily achieved with end-effector control alone. With whole arm control, we are able to coordinate the movement of the upper arm, elbow, and forearm in addition to the end-effectors, enabling more complex and stable bi-manual manipulation strategies.

In Fig.~\ref{fig:openarm_elbow_retrieval} we teleoperate an OpenArm manipulator bi-manually. The right arm is used to grab an object from the elbow of the left hand while the left arm presents the elbow in a convenient position for this interaction. The right end-effector and left elbow need to be simultaneously controlled for the interaction to be feasible and stable.

In Fig.~\ref{fig:sciurus_untangle_cable} the robot performs cable untangling by holding one cable using one hand while pulling with the other. The elbow and upper arm need to be carefully positioned to avoid collision with the box.

\subsection{Posture-Based Force \& Load Optimisation}

\begin{figure}[t!]
  \vspace{2mm}
  \centering
  \resizebox{0.9\columnwidth}{!}{%
  \begin{tikzpicture}
    \node[anchor=south, draw=black, line width=0.6pt, inner sep=0pt] at (1.35,4.5) {\includegraphics[height=49pt, trim=150 80 200 80, clip]{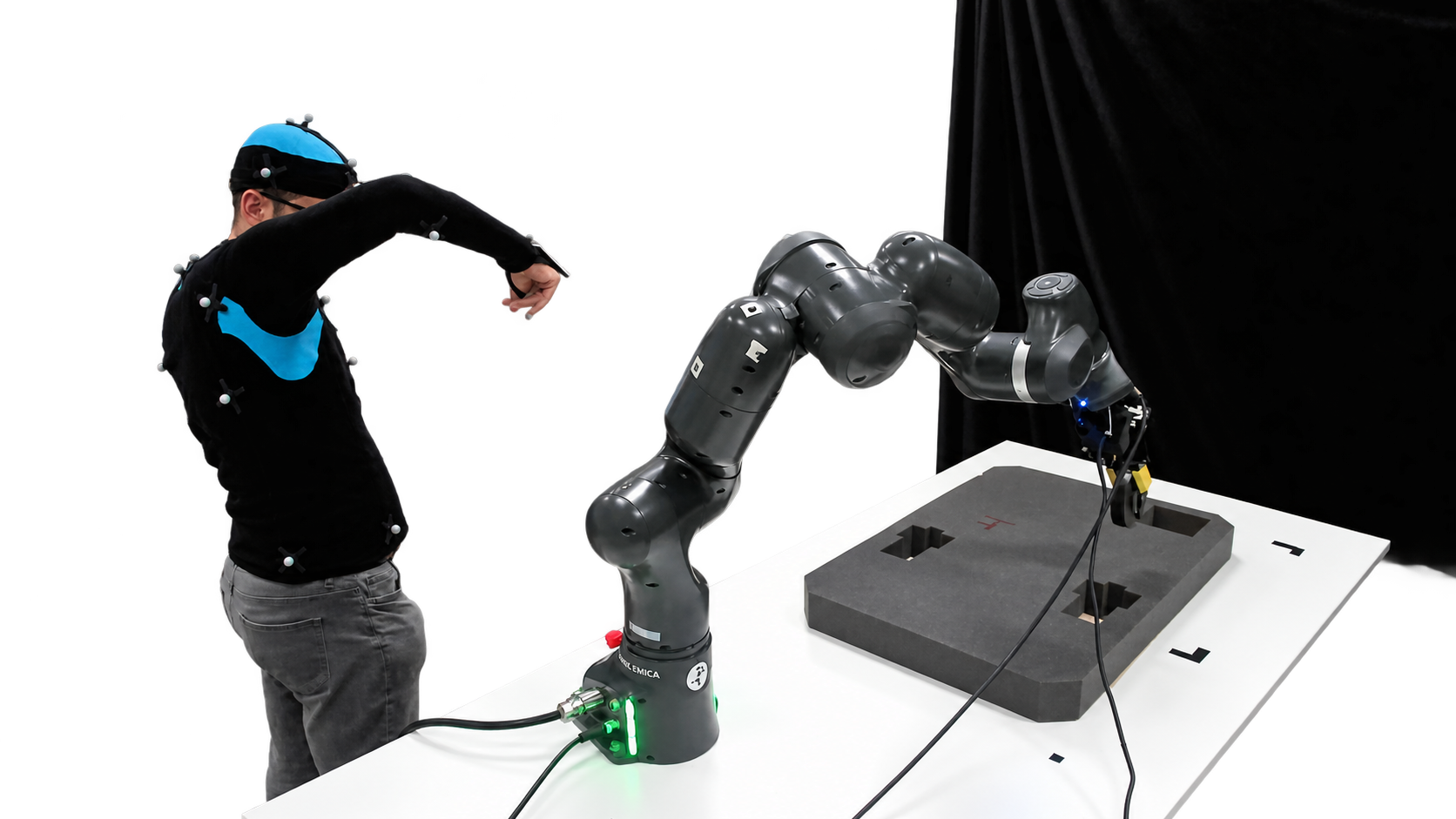}};
    \node[anchor=south, draw=black, line width=0.6pt, inner sep=0pt] at (4.45,4.5) {\includegraphics[height=49pt, trim=150 80 200 80, clip]{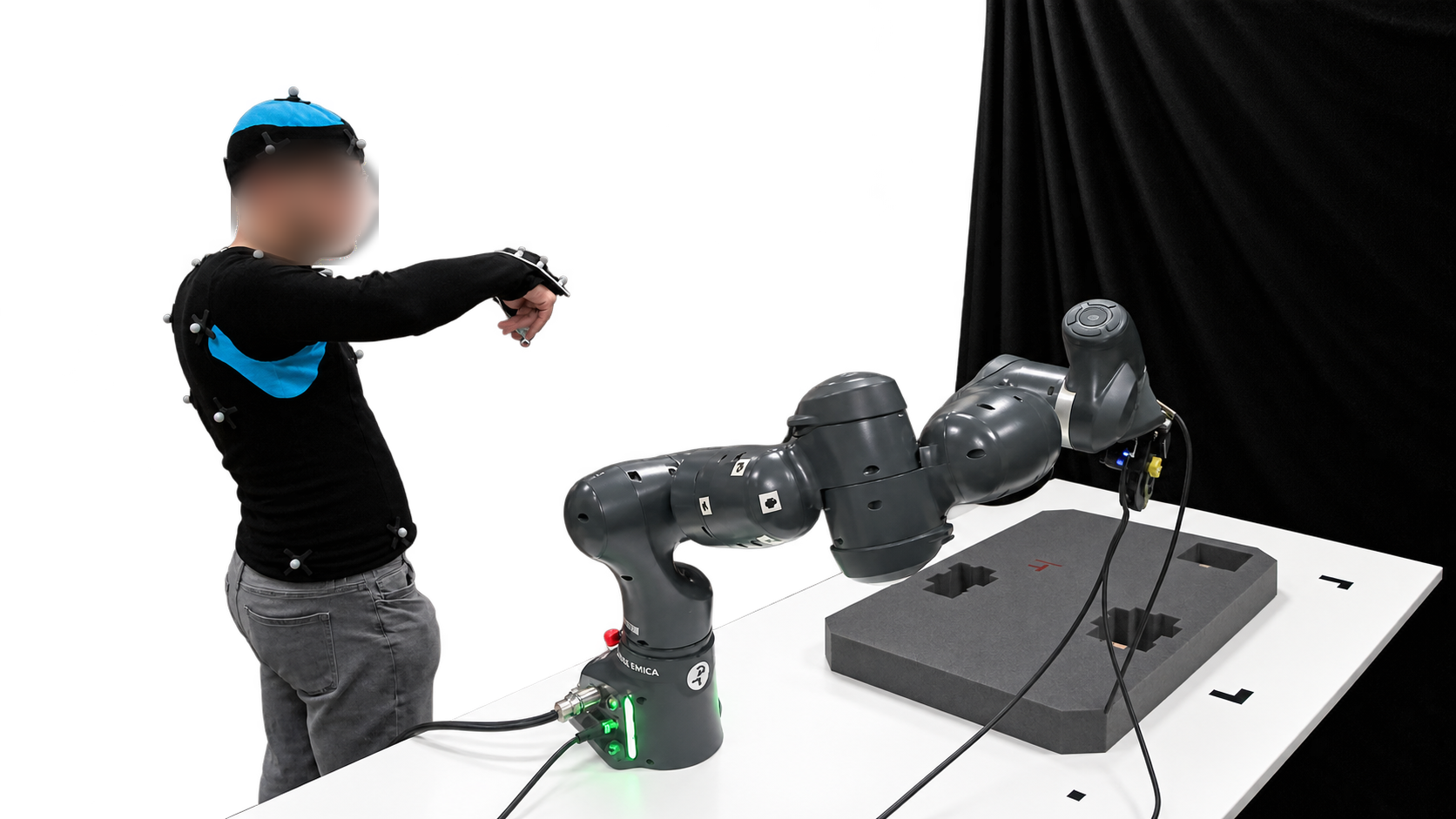}};
    \hspace{-0.1cm}
    \begin{axis}[
        ybar,
        width=0.88\columnwidth,
        height=6cm,
        bar width=9pt,
        trim axis left,
        area legend,
        every axis plot/.append style={draw=none},
        symbolic x coords={Elbow up, Elbow down},
        xtick=data,
        enlarge x limits=0.5,
        ylabel={Average absolute effort (N\,m)},
        ymin=0, ymax=52,
        ymajorgrids=true,
        legend style={at={(1.02,0.5)}, anchor=west, legend columns=1,
                      /tikz/every even column/.append style={column sep=3pt}},
      ]
      \addplot[fill=figureblue]  coordinates {(Elbow up,0.67)  (Elbow down,0.62)};
      \addplot[fill=figurered]         coordinates {(Elbow up,34.77) (Elbow down,27.65)};
      \addplot[fill=figuregreen] coordinates {(Elbow up,18.51) (Elbow down,38.91)};
      \addplot[fill=figureorange]      coordinates {(Elbow up,28.42) (Elbow down,11.96)};
      \addplot[fill=figureviolet]      coordinates {(Elbow up,1.06)  (Elbow down,1.26)};
      \addplot[fill=figurecyan]        coordinates {(Elbow up,6.37)  (Elbow down,6.87)};
      \addplot[fill=figuregray]        coordinates {(Elbow up,0.22)  (Elbow down,0.29)};
      \legend{J1,J2,J3,J4,J5,J6,J7}

      \node[font=\small, align=center] at (axis cs:Elbow up,46)   {Total: 90.01\,N\,m};
      \node[font=\small, align=center] at (axis cs:Elbow down,46) {Total: 87.56\,N\,m};
    \end{axis}
  \end{tikzpicture}
  }%
  \caption{Average absolute per-joint effort for elbow-up and elbow-down configurations during lifting tasks}
  \label{fig:lifting_effort}
\end{figure}
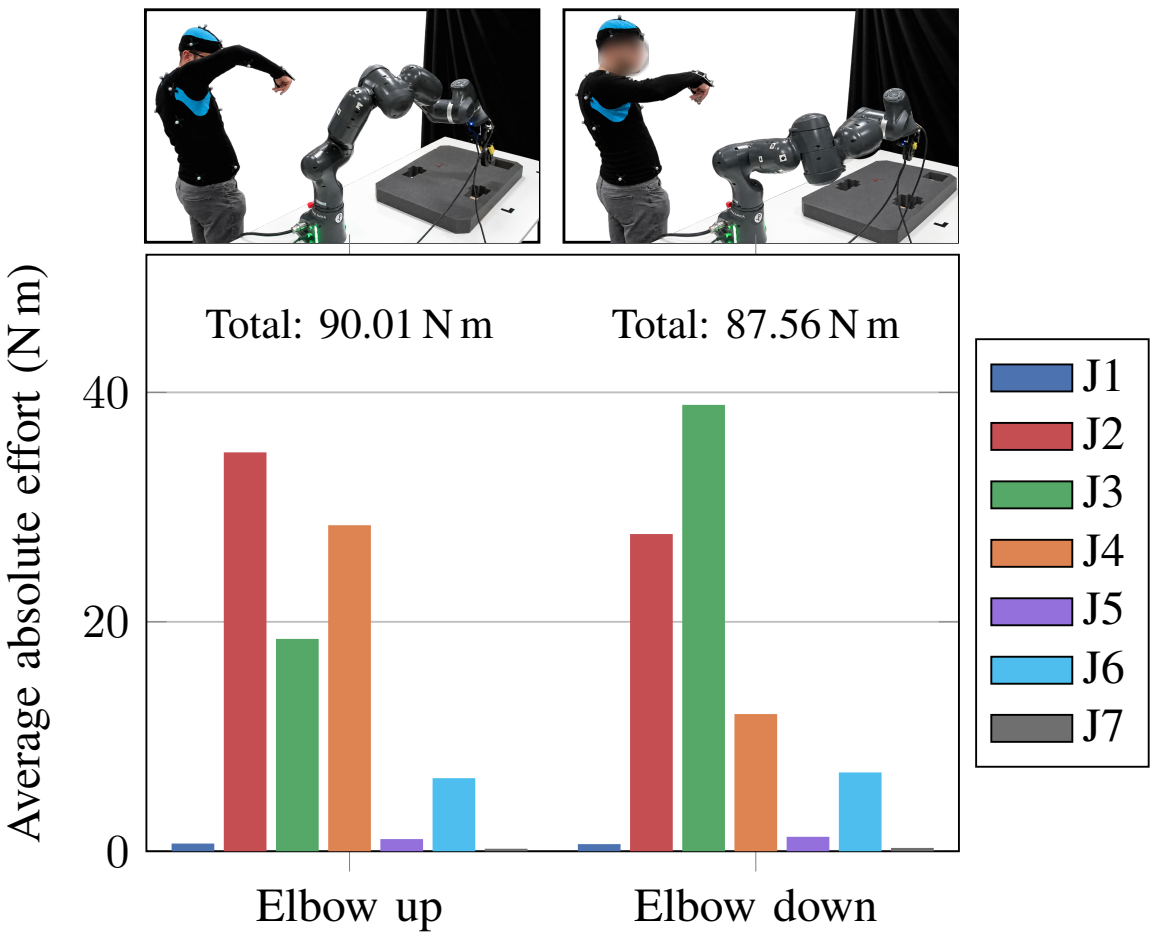

Controlling the whole posture of the robot arm enables operators to optimise task performance, force capability, joint loading, and thermal management by optimising robot configurations throughout operation. A Franka robot arm is teleoperated to pick up weights. While the arm is stationary in mid-air, torque values sensed at the joints of the robot arm are recorded. The same motion is repeated with 2 different elbow arrangements, elbow up and elbow down. The resultant plot (Fig.~\ref{fig:lifting_effort}) shows the elbow down arrangement transfers stress from joints 2 and 4 to joint 3 while reducing the total effort by 2.72\%.

If the operator only controls the end-effector, and the robot remains in a fixed posture, for long-running periods, excessive stress accumulates on specific joints, leading to potential motor overheat and imbalanced wear. Our method enables strategic teleoperation of all joints to achieve optimal arm postures, potentially reducing joint stress, distributing heating more evenly across the arm, and improving task performance \cite{kapusta_task-centric_2019}.

\section{Tunable Compliance for Safe\\and Robust Interaction\label{sec:compliance}}

One major advantage of using virtual model control is that the dynamic response of the robot can be tuned easily by changing the parameter of the virtual springs and damper. This is akin to humans tensing or relaxing the muscles in the arm depending on whether the task requires high compliance or high stiffness.

In our parallel spring-damper linkage structure, setting the stiffness of the springs low causes low force to be applied to the robot in response to operator motion. In the scenario where the robot comes in contact with an object or obstacle, as the operator continue to move their arm, the springs get stretched, exerting a force on the object. With low stiffness setting, this force is relatively small, allowing for the robot arm to yield to obstacles or slide along surfaces exhibiting the compliant behaviour. Conversely, high stiffness results in larger forces being applied, making the robot less compliant but more precise in following the operator's intended motion.

\subsection{Compliance Tuning}

\begin{figure}[t]
    \vspace{1mm}

    % \centering
    \begin{tikzpicture}
        \hspace{-0.1cm}
        \begin{axis}[
            trim axis left,
            name=trajectory,
            width=0.58\columnwidth,
            height=4.3cm,
            xmin=-0.126, xmax=0.510,
            ymin=0.33, ymax=0.74,
            xlabel={X (m)},
            ylabel={Z (m)},
            grid=major,
            grid style={gray!35},
            tick label style={font=\scriptsize},
            label style={font=\scriptsize},
            scaled ticks=false,
            line width=0.8pt,
        ]
            \addplot[figuregreen, line width=1.2pt]
                table[
                    col sep=comma,
                    x=x_m, y=z_m,
                    restrict expr to domain={\thisrow{series_id}}{1:1},
                ] {scripts/figure_of_8_trajectory.csv};
            \addplot[figurered, line width=1.2pt]
                table[
                    col sep=comma,
                    x=x_m, y=z_m,
                    restrict expr to domain={\thisrow{series_id}}{2:2},
                ] {scripts/figure_of_8_trajectory.csv};
            \addplot[figureblue, line width=1.2pt]
                table[
                    col sep=comma,
                    x=x_m, y=z_m,
                    restrict expr to domain={\thisrow{series_id}}{3:3},
                ] {scripts/figure_of_8_trajectory.csv};
            \addplot[gray, dashed, line width=1.2pt]
                table[
                    col sep=comma,
                    x=x_m, y=z_m,
                    restrict expr to domain={\thisrow{series_id}}{0:0},
                ] {scripts/figure_of_8_trajectory.csv};
        \end{axis}
        \hspace{-0.2cm}
        \begin{axis}[
            at={(trajectory.east)},
            anchor=west,
            xshift=0.35cm,
            width=0.58\columnwidth,
            height=4.3cm,
            xmin=4, xmax=8.5,
            ymin=0.33, ymax=0.74,
            xlabel={Time (s)},
            yticklabels=\empty,
            ytick style={draw=none},
            grid=major,
            grid style={gray!35},
            tick label style={font=\scriptsize},
            label style={font=\scriptsize},
            scaled ticks=false,
            line width=0.8pt,
            legend style={
                font=\scriptsize,
                at={(0.0,1.03)},
                anchor=south,
                legend columns=4,
                draw=none,
                /tikz/every even column/.append style={column sep=2pt},
            },
        ]
            \addplot[figuregreen, line width=1.2pt]
                table[
                    col sep=comma,
                    x=time_s, y=z_m,
                    restrict expr to domain={\thisrow{series_id}}{1:1},
                ] {scripts/figure_of_8_time_series.csv};
            \addlegendentry{$k=10$}
            \addplot[figurered, line width=1.2pt]
                table[
                    col sep=comma,
                    x=time_s, y=z_m,
                    restrict expr to domain={\thisrow{series_id}}{2:2},
                ] {scripts/figure_of_8_time_series.csv};
            \addlegendentry{$k=25$}
            \addplot[figureblue, line width=1.2pt]
                table[
                    col sep=comma,
                    x=time_s, y=z_m,
                    restrict expr to domain={\thisrow{series_id}}{3:3},
                ] {scripts/figure_of_8_time_series.csv};
            \addlegendentry{$k=400$}
            \addplot[gray, dashed, line width=1.2pt]
                table[
                    col sep=comma,
                    x=time_s, y=z_m,
                    restrict expr to domain={\thisrow{series_id}}{0:0},
                ] {scripts/figure_of_8_time_series.csv};
            \addlegendentry{Human}
        \end{axis}
    \end{tikzpicture}
    \caption{Operator Hand and end-effector trajectory for a figure-of-8 path performed under different stiffness settings.}
    \label{fig:figure_of_8_trajectory}
\end{figure}
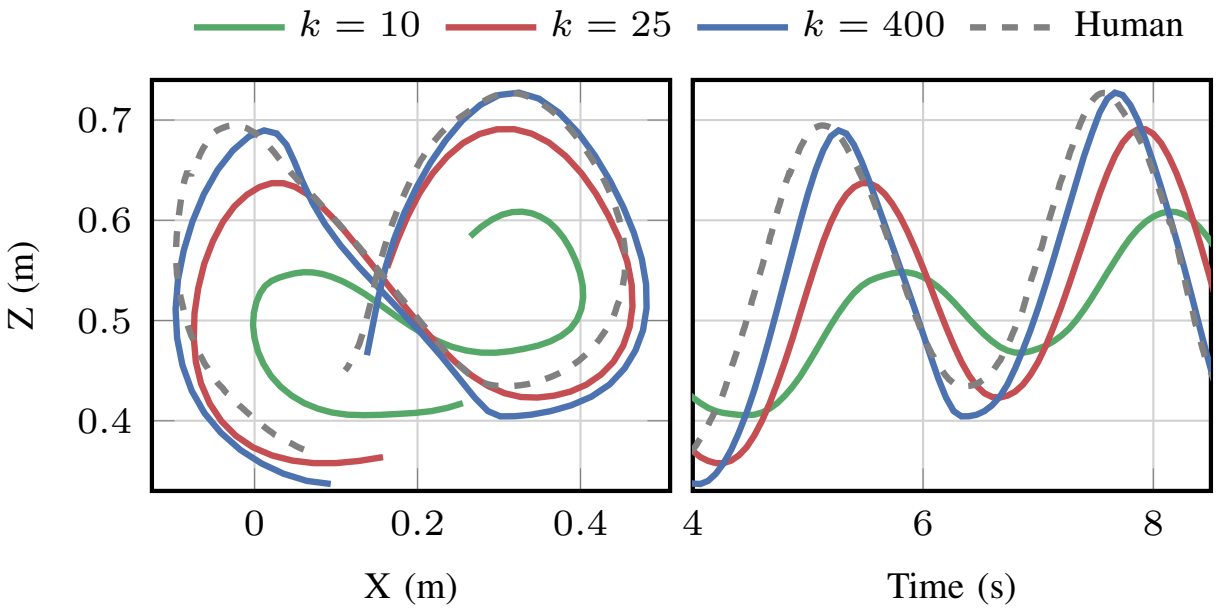

To illustrate this unique capability, we have the operator trace a figure of 8 in the air and show the end-effector position of the robot. Both trajectories are projected into a 2D plane and drawn in Fig.~\ref{fig:figure_of_8_trajectory} along with an amplitude-time plot. We can see that high stiffness of the springs allows the robot to follow the human hand trajectory more precisely during high-speed and dynamic motions with less delay. Low stiffness, on the other hand, results in a more compliant but less precise behaviour.

\subsection{Contact-rich Manipulation}

\begin{figure}[t]
    \vspace{2mm}
    \centering
    \includegraphics[height=26mm,trim=200mm 10mm 80mm 120mm,clip]{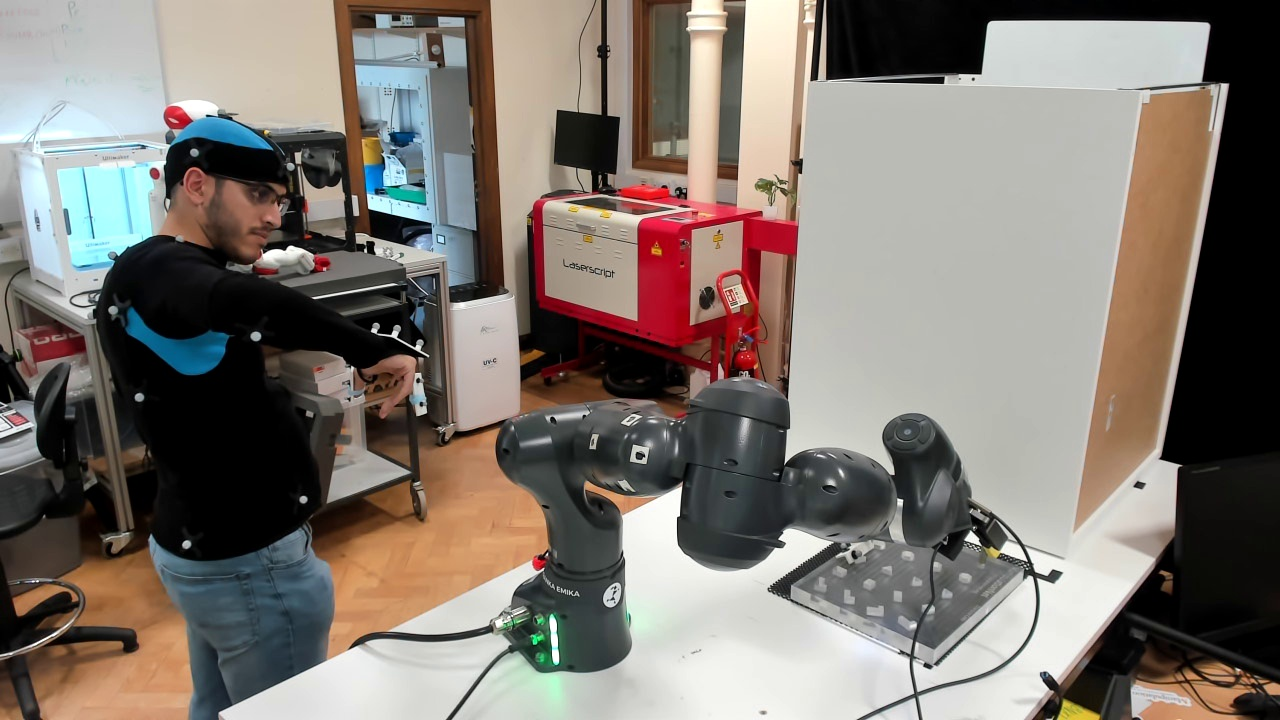}
    \includegraphics[height=26mm,trim=20mm 0 10mm 0,clip]{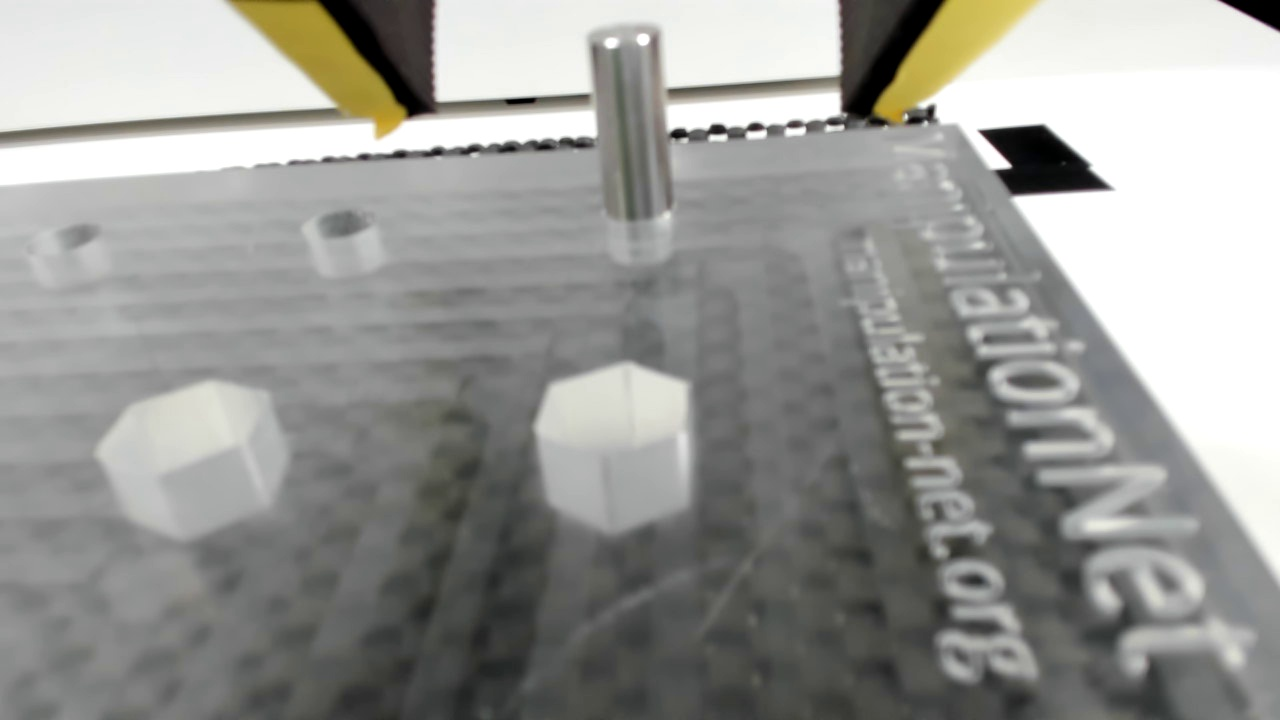}
    \caption{Peg in the hole task performed on the ManipulationNet benchmark setup under different stiffness settings.}
    \label{fig:peg_in_hole_compliance}
\end{figure}

Compliance is beneficial in contact-rich scenarios where the robot needs to adapt to external forces. We perform peg-in-the-hole extraction and insertion task (Fig.~\ref{fig:peg_in_hole_compliance}) from ManipulationNet benchmark\cite{chenManipulationNetInfrastructureBenchmarking2026}. The peg used is cylindrical and the hole has 0.02 mm tolerance. The task is performed 10 times in both low and high stiffness settings. The jitter in each case is reported. The jitter is defined as the RMS of the end-effector position error after low-pass smoothing when compared to the original trajectory. Lower jitter means the trajectory is smoother and has fewer small vibrations.

As shown in table \ref{tab:stiffness_comparison}, in low stiffness setting, the task is completed with much lower jitter on the robot than the high stiffness setting. The human operator trajectory actually has higher jitter in the low stiffness case, but it is absorbed by the virtual damper and does not transfer to the robot. Qualitatively, the high stiffness manipulation causes the robot end-effector to abruptly collide with the base board if the peg is not perfectly aligned with the hole, dragging the baseboard across the table at times. In the compliant case, the peg can slide across the baseboard while remaining in contact and would self align with the hole and insert smoothly.

\begin{table}[t]
    \centering
    \caption{Performance comparison of high/low stiffness in peg-in-the-hole task. Jitter and completion time calculated over successful trials and reported as mean $\pm$std.}
    \label{tab:stiffness_comparison}
    \scriptsize
    \setlength{\tabcolsep}{3pt}
    \begin{tabular}{ccccc}
        \Xhline{1.0pt}
        \makecell{\textbf{Stiffness}\\\textbf{(N/m)}} &
        \makecell{\textbf{Success}\\\textbf{Rate (\%)}} &
        \makecell{\textbf{Robot Jitter}\\\textbf{(mm)}} &
        \makecell{\textbf{Human Jitter}\\\textbf{(mm)}} &
        \makecell{\textbf{Completion}\\\textbf{Time (s)}} \\
        \hline
        50  & 80 & 0.37 $\pm$0.07 & 4.11 $\pm$0.89 & 39.7 $\pm$8.84 \\
        400 & 70 & 1.10 $\pm$0.13 & 3.83 $\pm$0.77 & 36.4 $\pm$14.57 \\
        \Xhline{1.0pt}
    \end{tabular}
\end{table}

\section{Data Collection and Learning\label{sec:data_collection}}

\subsection{Enhanced Data Collection}

By replaying human motion capture data back into the system, we show that it is possible to collect multiple visually diverse demonstrations from a single human teleoperated episode.

The robot arm is teleoperated to chop a piece of playdough. The original human tracking data is recorded and played back into the teleoperation pipeline. We vary the size and colour of the playdough, and the height of the chopping board (Fig.~\ref{fig:playdough_chopping_experiment}). The speed of playback can be increased or decreased to generate demonstrations at different temporal scales. Temporal diversity is useful because teleoperation is limited by human physical ability and reaction time. Robots are usually capable of faster execution than human teleoperation. In all these cases, the replayed demonstration can still lead the robot to successfully complete the task without a human teleoperator.

The initial human demonstration itself serves as a robust open-loop policy. Due to the system's compliance, the robot can adapt to a range of task parameters while following a single human trajectory. In contrast, joint-to-joint mapping typically requires high joint-space gains to achieve responsive, stable end-effector motion, sacrificing compliance and limiting adaptation to changes in task parameters. Our findings corroborate \cite{pan2025spider} which showed that retargeting as an open-loop policy is effective in dynamic manipulation tasks. Furthermore, the visual and temporal diversity introduced through replaying allows for better generalization when training learning-based policies, enriching the collected dataset without additional human demonstrations.

\newcommand{\thirdPersonPhotoPlayDough}[1]{%
    \includegraphics[
        width=0.32\linewidth,
        trim=130mm 20mm 100mm 80mm,
        clip
    ]{#1}%
}

\newcommand{\thirdPersonPhotoTomato}[1]{%
    \includegraphics[
        width=0.32\linewidth,
        trim=130mm 60mm 100mm 40mm,
        clip
    ]{#1}%
}

\begin{figure}[t!]
\centering
\begin{subfigure}[b]{0.98\linewidth}
    \centering
    \caption{Playdough Chopping}
    \thirdPersonPhotoPlayDough{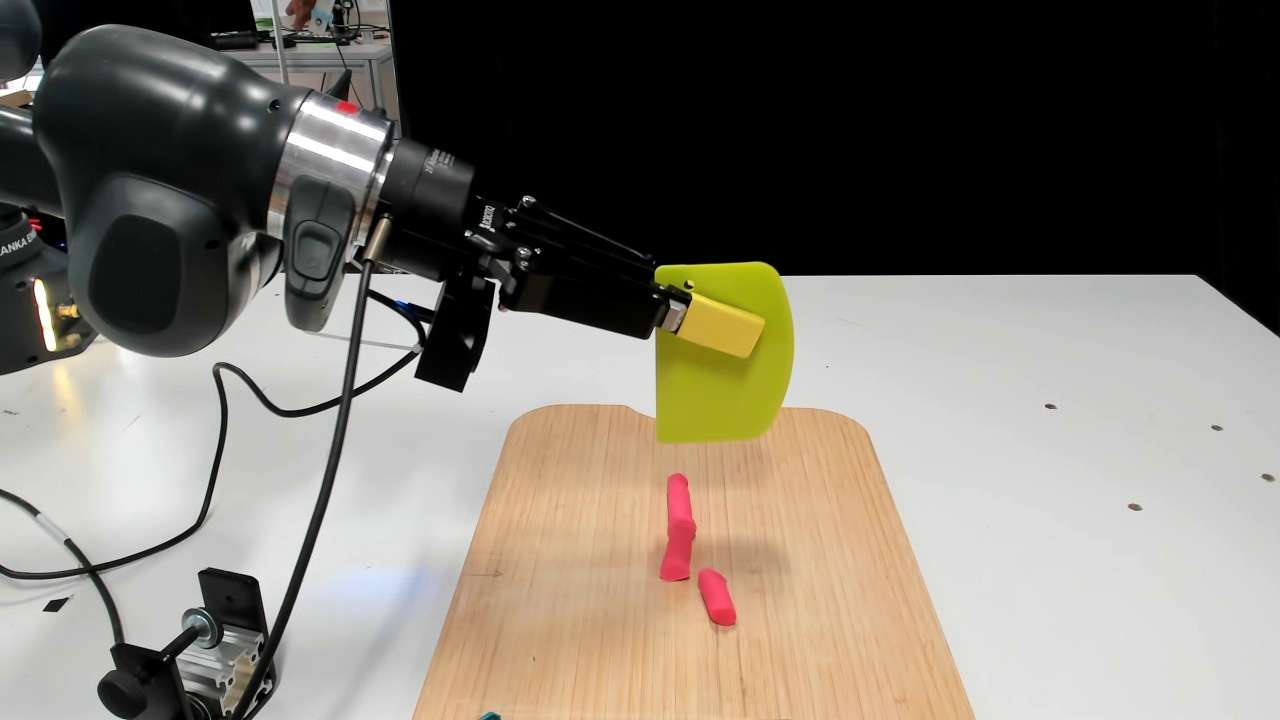}
    \thirdPersonPhotoPlayDough{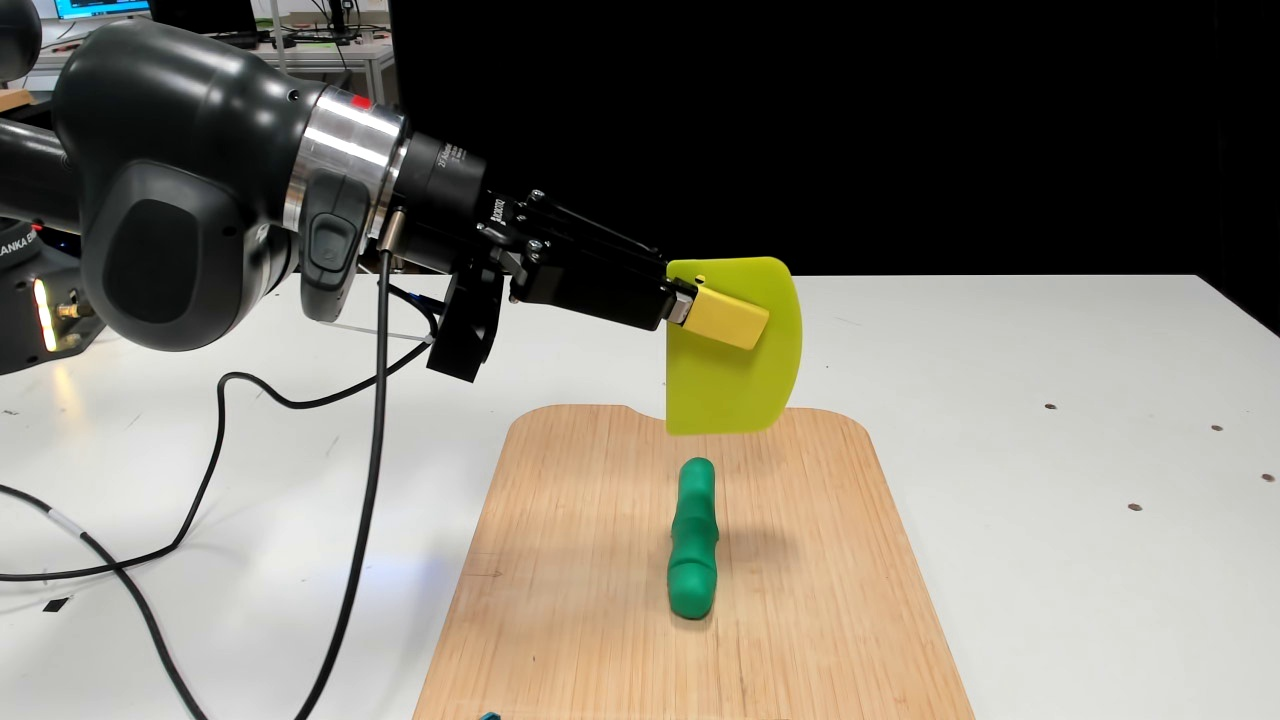}
    \thirdPersonPhotoPlayDough{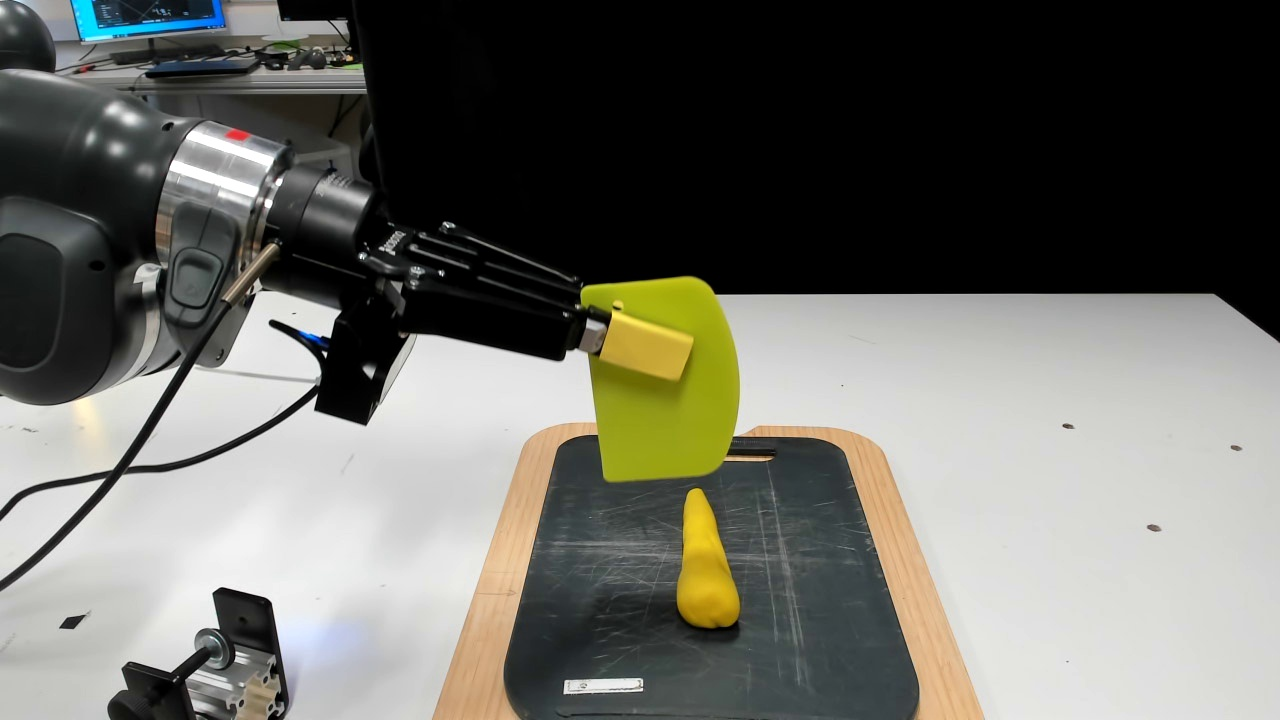}
    \label{fig:playdough_chopping_experiment}
\end{subfigure}
\begin{subfigure}[b]{0.98\linewidth}
    \centering
    \caption{Pick and Place}
    \thirdPersonPhotoTomato{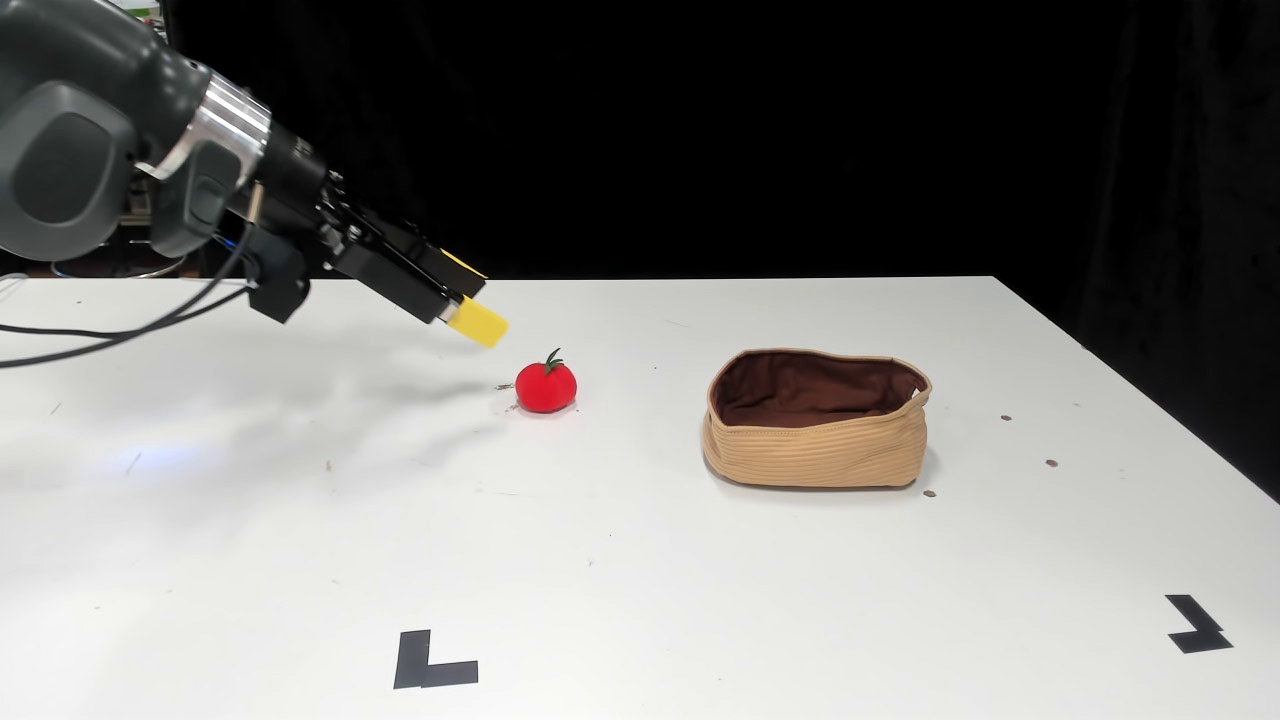}
    \thirdPersonPhotoTomato{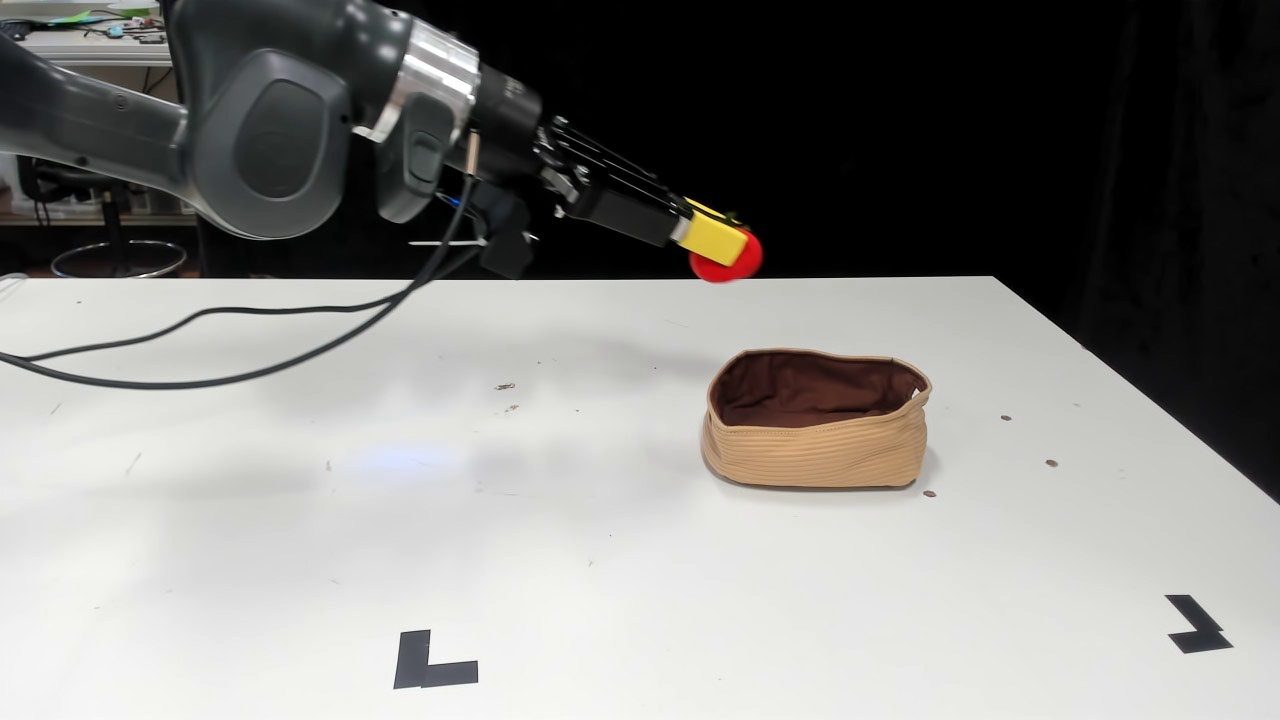}
    \thirdPersonPhotoTomato{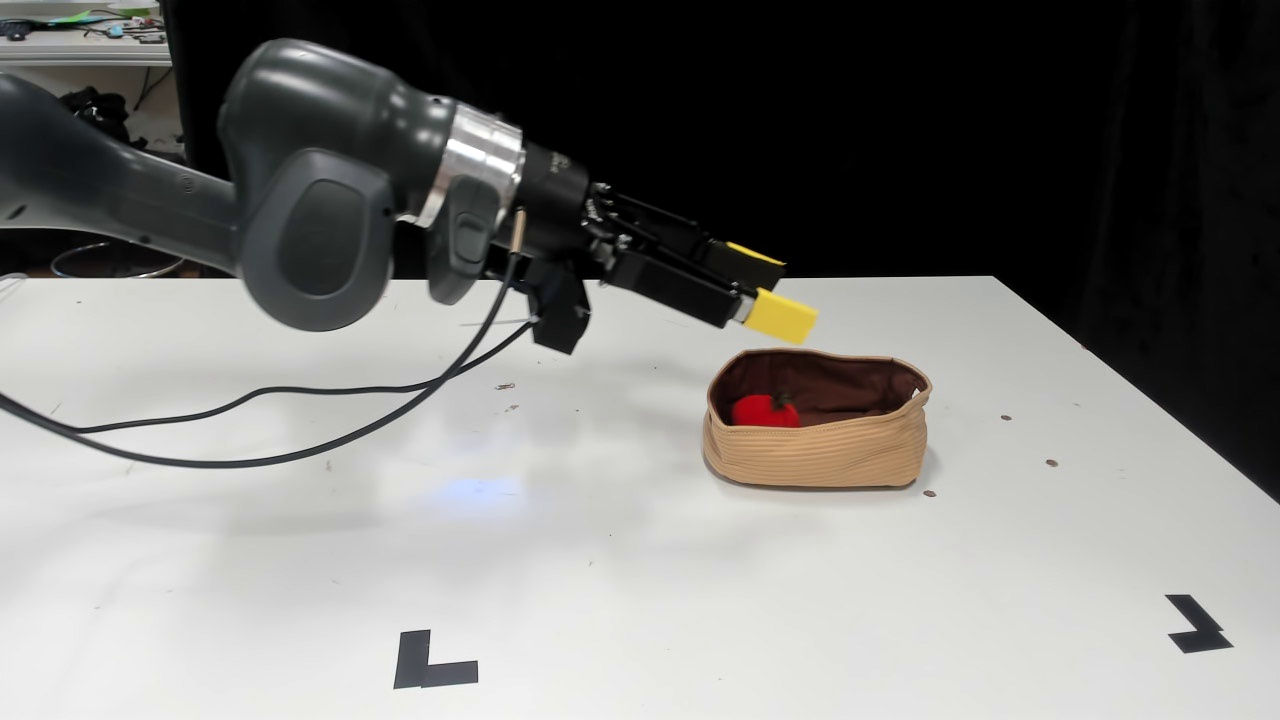}
    \label{fig:pick_up_tomato}
\end{subfigure}
\caption{(a): Enhanced data collection from a single human demonstration, showing original (left) and visually augmented versions (middle and right) of the playdough chopping task. (b): Teleoperated data collection. Picking up a tomato and placing it in a basket. }
\end{figure}

\subsection{Extracting data for standard VLA training}

Standard VLA relies on end-effector pose trajectory and vision inputs to learn a policy. We show that the data collected via WARM-T system is suitable for standard imitation learning.

A Franka robot arm is teleoperated to pick up a tomato toy and place it into a storage tray. 175 episodes of demonstration data are recorded and are used to train a diffusion policy from scratch. The demonstrations took less than 40 min to collect in wall-clock time and generated 18 min of training data at 30 fps.

The policy predicts 60 steps of future end-effector pose from the current camera inputs and proprioception. This trajectory is then executed asynchronously via a virtual model controller. The controller attaches the current end-effector to the desired pose with springs and dampers. By changing the spring and damper parameters, we can achieve different tuning of dynamics of the autonomous execution.

We set the policy to autonomously control the robot in real world rollout. In each rollout, we randomise the starting position of the gripper and the location of the tomato toy. In 20 rollouts, the policy successfully picked up and placed the tomato toy in the basket 16 times, an 80\% success rate.

% \section{Limitations and Future Work}

\section{Conclusion and Future Work}

We present WARM-T, a Whole-ARM Teleoperation framework that maps human arm pose to robot joint torques through virtual springs and dampers. By distributing virtual attachments along the human and robot arms and using virtual model control to convert the resulting forces into joint torques, the method enables continuous control of both end-effector motion and arm posture, including redundant joints. 
% The same retargeting  heuristic applies unmodified to robots with differing morphologies while remaining responsive and compliant.

Our experiments illustrated whole-arm manipulation in tasks involving reaching into constrained spaces, handling objects with the elbow, and coordinating multiple contact points. We also showed how spring stiffness can be tuned to trade tracking precision against compliance. Finally, we showed that the collected demonstrations can be effectively used to enhance data diversity and train policies for autonomous task execution.
Together, these results suggest that our whole-arm, compliant teleoperation method can support dexterous task execution and practical demonstration collection for robot learning. All software can be found at {\small\url{https://cam-cambridge.github.io/warm-t-website}}.

While WARM-T demonstrates promising capabilities, 
% in whole-arm teleoperation
there are several limitations and avenues for future work.
The framework currently requires parameter tuning for the virtual spring and dampers to achieve the desired balance between compliance and tracking precision when porting to unseen robots or task scenarios. Future work will explore automatic tuning by leveraging the contextual understanding capabilities in large language models.

The framework collects more comprehensive demonstration data than is used for training standard VLA policies. The error between the human and robot pose, for example, is a proxy to intended contact forces applied during the task, while the torque reading from the joints provides external force information. Future work will explore how to leverage this tactile information for more effective policy learning.

\bibliographystyle{IEEEtran}
\bibliography{combined_refs}

\end{document}